%% file: main.tex
\documentclass[10pt,twocolumn,letterpaper]{article}

\usepackage[pagenumbers]{cvpr} 

\input{preamble}

\definecolor{cvprblue}{rgb}{0.21,0.49,0.74}
\usepackage[pagebackref,breaklinks,colorlinks,allcolors=cvprblue]{hyperref}
\usepackage{subcaption}
\usepackage{cuted}
\usepackage{graphicx}
\usepackage{caption}
\usepackage{booktabs,pifont}
\usepackage{amsmath}
\usepackage{colortbl}
\usepackage{xcolor}
\usepackage{tikz}
\usepackage{stfloats}
\usepackage{pgfplots}\pgfplotsset{compat=1.18}

\def\confName{CVPR}
\def\confYear{2027}

\title{LoRAception: Predicting and Composing LoRAs for Content-Preserving Style Transfer}

\newcommand{\authorentry}[3]{%
  \parbox[c][4.0\baselineskip][c]{0.28\textwidth}{%
    \centering
    \strut #1\\
    \strut #2\\
    {\tt\small\strut #3}%
  }%
}

\author{
\begin{tabular}{@{}ccc@{}}
\authorentry{O\u{g}uz Ka\u{g}an Hitit}{UCLA}{ohitit@ucla.edu} &
\authorentry{Hakan \c{C}apuk}{Ko\c{c} University}{hcapuk20@ku.edu.tr} &
\authorentry{\.{I}dil G\"{o}rg\"{u}l\"{u}}{University of Cambridge}{ig494@cam.ac.uk} \\[3.3em]
\authorentry{Damla G\"{o}rg\"{u}l\"{u}}{University of Cambridge}{dg758@cam.ac.uk} &
\authorentry{Erkut Erdem}{Hacettepe University}{erkut@cs.hacettepe.edu.tr} &
\authorentry{Aykut Erdem}{Ko\c{c} University}{aerdem@ku.edu.tr}
\end{tabular}
}

\begin{document}
\maketitle
\begin{strip}
    \centering
\includegraphics[width=\textwidth]{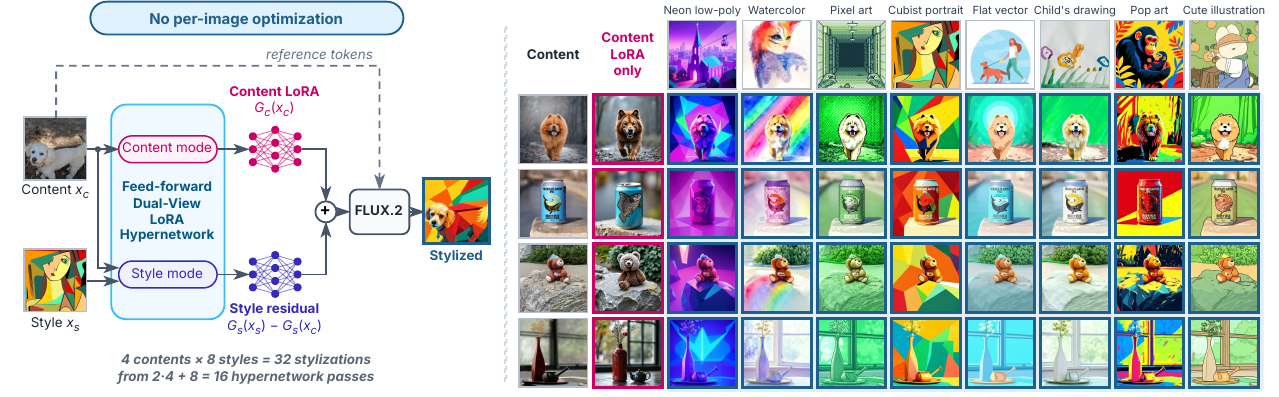}    \captionof{figure}{\textbf{One hypernetwork, two LoRAs.} A single feed-forward hypernetwork predicts a content LoRA and a style residual from two images and composes them into one LoRA for FLUX.2, which additionally receives the content image as reference tokens; no per-image optimization is required. The content LoRA alone, without reference tokens, already preserves subject and layout (\emph{Content LoRA only}); combined with the residual of any style image, it yields content-preserving stylizations.}
    \label{fig:teaser}
    \captionsetup{hypcap=true}
\end{strip}

\input{sec/0_abstract}    
\input{sec/1_intro}
\input{sec/2_related_work}

\input{sec/3_preliminaries}

\input{sec/4_method}
\input{sec/5_experiments}

\input{sec/6_conclusion}
\input{sec/7_llm_usage}
{
    \small
    \bibliographystyle{ieeenat_fullname}
    \bibliography{main}
}

\clearpage
\input{sec/X_suppl_arxiv}

\clearpage
\input{sec/X_suppl_figures}
\end{document}

%% file: preamble.tex
\usepackage{cuted} 

\usepackage{currfile} 

\usepackage{caption} 

\newcommand{\todo}[2][]{{\color{red}#2}\if\relax\detokenize{#1}\relax\else\TODO{#1}\fi}
\newcommand{\TODO}[1]{\textbf{\color{red}[TODO: #1]}}
\newcommand{\note}[1]{\TODO{#1}}
\ifdefined\hidenotes\renewcommand{\TODO}[1]{}\renewcommand{\note}[1]{}\fi  

\newcommand{\genrank}{16}
\newcommand{\Gs}{G_s}
\newcommand{\Gc}{G_c}

\newcommand{\cneutral}{c_0}
\newcommand{\ours}{Ours}
\newcommand{\supp}{the supplementary material}  

\renewcommand{\paragraph}[1]{{\vspace{1mm}\noindent \bf #1}.}

%% file: sec/0_abstract.tex
\begin{abstract}
Content-preserving style transfer aims to transfer the appearance of a reference image while retaining the subject and spatial structure of a content image. Recent image-to-LoRA hypernetworks enable feed-forward style adaptation, but their predictions primarily capture appearance rather than image-specific content. We introduce LoRAception, a framework that extends a pretrained style-LoRA hypernetwork to predict both content and style adaptations, enabling their composition directly in weight space. Using lightweight, switchable adapters, we learn to predict content LoRAs through self-reconstruction while preserving the original style predictor. We then adapt the content pathway to complement native image-reference conditioning by reconstructing original images from layout-preserving stylizations. To combine the predicted adaptations, we propose a residual composition rule that removes a dominant reference-independent component of style predictions, mitigating interference between content preservation and stylization. The resulting LoRA supports controllable style transfer without per-reference optimization, with independently predicted adaptations that can be cached and recombined across content-style pairs. Experiments demonstrate that content LoRAs encode image-specific spatial information beyond text prompts and substantially improve content preservation over style-only predictions. Under matched reference conditioning, residual composition also achieves stronger style alignment than the original style predictor. LoRAception thus enables feed-forward prediction and flexible composition of content and style adaptations from arbitrary reference images.

\end{abstract}

%% file: sec/1_intro.tex
\section{Introduction}
\label{sec:intro}
Content-preserving style transfer aims to render an image in the visual style of a reference while retaining its subject and spatial structure~\cite{review}. Balancing these objectives remains challenging in that strong stylization can alter the source geometry or introduce unwanted elements from the style reference, while strict content preservation can suppress the desired appearance changes. Existing approaches address this trade-off through image inversion or sampling-time optimization~\cite{chung2024styleid,xu2025stylessp,stylegallery2026}, per-reference LoRA training and fusion~\cite{frenkel2024blora,shah2024ziplora,yang2026splitflux}, or dedicated models trained on content-style-output triplets~\cite{xing2024csgo,wang2025omnistyle,styleexpert2026,wu2025uso}. General-purpose image editing models such as FLUX.2~\cite{flux2klein2026} also support reference-guided stylization. We explore a complementary direction: encoding content and style as image-specific model adaptations that can be predicted independently and composed without per-reference optimization.

Image-to-LoRA hypernetworks provide a promising foundation by predicting low-rank model adaptations directly from reference images in a single forward pass~\cite{ruiz2024hyperdreambooth,li2025hyperlora,duan2026i2l}. In particular, i2L~\cite{duan2026i2l} predicts style LoRAs for FLUX.2, but its training encourages the transfer of appearance while suppressing image-specific content. Consequently, the generated subject and scene remain largely determined by the text prompt. Extending this capability to content raises two challenges: First, a predicted LoRA must capture the identity and spatial arrangement of an individual image rather than merely its semantic category or visual style. Second, independently predicted content and style adaptations must be combined without compromising either content preservation or stylization.

We introduce \textbf{LoRAception}, a framework that extends a pretrained style-LoRA hypernetwork into a dual-purpose predictor of content and style adaptations (Fig.~\ref{fig:teaser}). We utilize switchable adapters that enable content prediction while leaving the original style pathway unchanged. To learn image-specific content, we first train the adapted hypernetwork through self-reconstruction under a content-agnostic prompt, with structural supervision encouraging the preservation of spatial relationships and boundaries. The resulting content LoRAs retain recognizable subject and layout information even without native reference-image conditioning. We then adapt the content predictor to operate alongside FLUX.2's reference-image conditioning. Rather than reconstructing an image from itself, which allows the generator to rely on the reference alone, we reconstruct the original image from layout-preserving stylizations. This encourages the predicted content LoRA to complement the information available through reference tokens.

Combining the predicted adaptations presents a separate challenge. Directly adding content and style LoRAs degrades content preservation while providing limited stylization. We observe that the pretrained style predictor produces weight updates dominated by a component shared across reference images, which can interfere with the content adaptation when the updates are added. To address this, we represent the desired style change as the difference between the style LoRAs predicted for the target style and the content image. This residual cancels the shared component and can be combined with the predicted content LoRA to form a single adaptation. A scalar coefficient controls the style strength, while independently predicted LoRAs can be cached and recombined across content-style pairs without further optimization.

We evaluate LoRAception on 120 content-style pairs against the pretrained image-to-LoRA predictor, native FLUX.2 editing, specialized stylization models, training-free methods, and approaches based on reference-specific LoRA fitting. Without reference-image conditioning, our content LoRAs preserve substantially more image-specific structure than the style-only predictor under matched prompts. With reference conditioning, residual composition improves style alignment over the original predictor while maintaining strong spatial fidelity, achieving style similarity comparable to native FLUX.2 editing. Although several specialized methods offer different or stronger content-style trade-offs, LoRAception demonstrates that content and style can be encoded as independently predicted, reusable model adaptations and composed for reference-guided stylization.

Our main contributions are:
\begin{itemize}
    \item We introduce a dual-purpose image-to-LoRA hypernetwork that predicts image-specific content and style adaptations. A two-stage reconstruction strategy learns content representations that operate both independently of and alongside native image-reference conditioning, while preserving the pretrained style predictor.
    \item We propose a residual composition strategy that mitigates interference between predicted content and style LoRAs by removing a dominant shared component of style predictions, enabling controllable content-preserving stylization through reusable weight-space adaptations without per-reference optimization.
\end{itemize}

%% file: sec/2_related_work.tex
\section{Related Work}
\label{sec:related_work}
\paragraph{Reference-based style transfer and editing} Early neural style transfer methods matched feature statistics through optimization~\cite{gatys2016style} or feed-forward networks~\cite{johnson2016perceptual,huang2017adain}. Diffusion-based approaches improve content preservation through attention manipulation~\cite{hertz2024stylealigned,chung2024styleid}, inversion or sampling-time interventions~\cite{xu2025stylessp,stylegallery2026,zhou2025attentiondistillation}. Other methods inject style through additional conditioning~\cite{ye2023ipadapter,wang2024instantstyle}, while CSGO~\cite{xing2024csgo}, OmniStyle~\cite{wang2025omnistyle}, StyleExpert~\cite{styleexpert2026}, and USO~\cite{wu2025uso} learn dedicated content-style conditioning from specialized training data. General-purpose editing models such as FLUX.2~\cite{flux2klein2026} and Qwen-Image-Edit~\cite{wu2025qwenimage} also support reference-guided stylization. In contrast, we represent content and style as independently predicted model-weight adaptations that can be reused across reference combinations.

\paragraph{Content and style adaptation with LoRAs} LoRA~\cite{hu2022lora} enables efficient model customization through low-rank weight updates. B-LoRA~\cite{frenkel2024blora} and SplitFlux~\cite{yang2026splitflux} exploit the distinct roles of network blocks in encoding content and style, while UnZipLoRA~\cite{liu2025unziplora} jointly learns compatible content and style LoRAs from a single image. Combining independently trained LoRAs can introduce interference, motivating methods that optimize merging coefficients~\cite{shah2024ziplora}, select layer-wise contributions~\cite{ouyang2025klora}, or use rank-constrained adaptations and timestep-dependent guidance~\cite{li2026craftlora}. LoRA.rar~\cite{shenaj2025lorarar} further amortizes merging by training a hypernetwork to predict coefficients for existing subject and style LoRAs. Related multi-concept customization methods address interference through gradient fusion or orthogonal subspaces~\cite{gu2023mixofshow,po2024orthogonal}. These approaches generally rely on reference-specific LoRA fitting, even when their subsequent composition is efficient. Our method instead predicts both adaptations directly from images, eliminating reference-specific fitting.

\paragraph{Hypernetworks for LoRA prediction} Hypernetworks~\cite{ha2017hypernetworks} amortize adaptation by predicting the weights of another network. HyperDreamBooth~\cite{ruiz2024hyperdreambooth} predicts identity LoRAs from face images with subsequent refinement, while HyperLoRA~\cite{li2025hyperlora} generates portrait-specific adaptations without per-subject fine-tuning. More recently, i2L~\cite{duan2026i2l} predicts style LoRAs directly from reference images, replacing per-style optimization with a single forward pass. Its training favors transferable appearance while suppressing image-specific content. We extend this pretrained predictor with a switchable content pathway that captures subject and spatial structure while retaining the original style pathway, allowing both adaptations to be predicted within a shared hypernetwork.

\paragraph{Weight-space composition and directional editing} Differences between model weights can encode transferable directions, as demonstrated by task arithmetic~\cite{ilharco2023task} and LoRA-based Concept Sliders~\cite{gandikota2024sliders}. Related directional operations have been explored in representation space for domain adaptation~\cite{gal2022stylegannada} and reducing content leakage during style conditioning~\cite{wang2024instantstyle}. Our approach applies this principle to predicted LoRA weights. We observe that style predictions contain a dominant component shared across reference images, which can interfere with content adaptations under direct addition. Subtracting the style predictions of the target style and content image cancels this shared component, yielding a style residual that can be combined with the predicted content LoRA without additional optimization.

%% file: sec/3_preliminaries.tex
\section{Preliminaries}
\label{sec:prelim}

\paragraph{FLUX.2 and flow matching}
We build on FLUX.2-klein-base-4B~\cite{flux2klein2026}, a rectified-flow transformer~\cite{liu2023rectifiedflow,lipman2023flowmatching} that generates VAE latents conditioned on text and, optionally, on reference images. Its architecture consists of 5 double-stream and 20 single-stream blocks. Given a clean latent $z_0$, Gaussian noise $\epsilon\sim\mathcal{N}(0,I)$, and a noise level $\sigma$, the noisy latent is $z_\sigma=(1-\sigma)z_0+\sigma\epsilon$. The model predicts the velocity $\epsilon-z_0$ using the flow-matching objective
\begin{equation}
  \mathcal{L}_{\mathrm{FM}}
  = \mathbb{E}_{z_0,\epsilon,\sigma}
    \big\|v_\theta(z_\sigma,\sigma,c)-(\epsilon-z_0)\big\|_2^2,
  \label{eq:fm}
\end{equation}
where $c$ denotes the text conditioning. A single velocity prediction yields a clean-latent estimate $\hat z_0=z_\sigma-\sigma v_\theta(z_\sigma,\sigma,c)$,
which we decode to obtain $\hat x$ for our auxiliary training losses (\cref{sec:objective}). Sampling uses classifier-free guidance~\cite{ho2022cfg},
\begin{equation}
  \hat v = v_\theta(z_\sigma,\sigma,\varnothing)
  + w\big[v_\theta(z_\sigma,\sigma,c)
  -v_\theta(z_\sigma,\sigma,\varnothing)\big],
  \label{eq:cfg}
\end{equation}
where $w$ is the guidance scale and $\varnothing$ denotes the empty prompt. Reference-image conditioning and LoRA updates are omitted from the notation here and made explicit in our inference formulation.

\paragraph{LoRA and weight-space composition}
LoRA~\cite{hu2022lora} adapts a frozen weight matrix $W_\ell\in\mathbb{R}^{d_o\times d_i}$ through a low-rank update $B_\ell A_\ell$, where $A_\ell\in\mathbb{R}^{r\times d_i}$ and $B_\ell\in\mathbb{R}^{d_o\times r}$. We denote a LoRA over target layers $\mathcal{T}$ by $\Delta=\{(A_\ell,B_\ell)\}_{\ell\in\mathcal{T}}$. Weighted sums of LoRAs targeting the same layers can be represented exactly by concatenating their factors:
\begin{equation}
  \textstyle\sum_{k=1}^{K}\alpha_k B_k A_k
  = [\,\alpha_1 B_1,\ldots,\alpha_K B_K\,]
    [\,A_1;\ldots;A_K\,].
  \label{eq:lincomb}
\end{equation}
The resulting factorization has rank parameter equal to the sum of the constituent ranks, although its effective matrix rank may be smaller. This property allows multiple predicted LoRAs to be composed into a single adapter without approximation or additional optimization.

\paragraph{Image-to-LoRA (i2L)}
Image-to-LoRA (i2L)~\cite{duan2026i2l} is a pretrained hypernetwork that predicts style LoRAs for FLUX.2 from reference images. A frozen SigLIP2
encoder~\cite{tschannen2025siglip2} extracts visual tokens $e(x)$, which are processed with learned queries by a transformer-based hypernetwork $H_\phi$.
The resulting features are decoded into rank-$\genrank$ LoRA factors for the input and output projections of the 20 single-stream blocks:
\begin{equation}
  \Gs(x) = H_\phi(e(x))
  = \{(A_\ell(x),B_\ell(x))\}_{\ell\in\mathcal{T}}.
  \label{eq:i2l}
\end{equation}
i2L is trained on image pairs that share a visual style but depict different content, encouraging style-specific adaptation while suppressing image-specific content. We build on this pretrained predictor to learn a content-LoRA generator while retaining its original style-prediction capability.

%% file: sec/4_method.tex
\section{Method}
\label{sec:method}

\begin{figure*}[t]

  \centering
  \includegraphics[width=\textwidth]{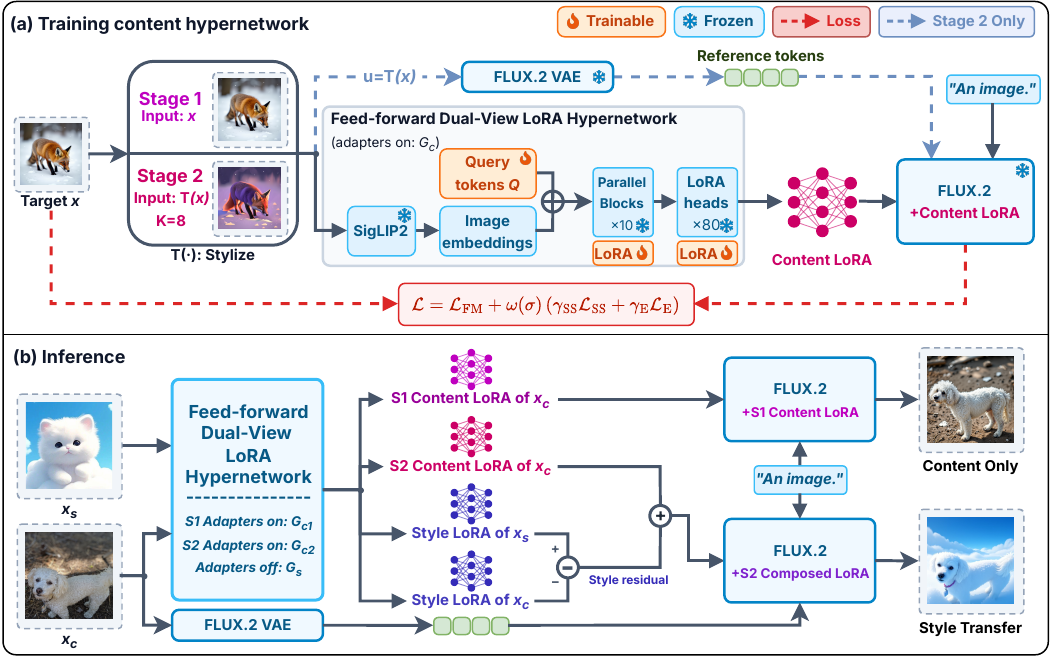}
    \caption{\textbf{Method overview.}
    (a)~\emph{Training.} Switchable adapters turn a pretrained style-LoRA hypernetwork $\Gs(x)$ into a content-LoRA hypernetwork $\Gc(x)$. Stage~1 reconstructs $x$ from $x$ itself; Stage~2 reconstructs $x$ from a layout-preserving stylization $T(x)$, which also enters FLUX.2 as reference tokens. Only the adapters are trained. (b)~\emph{Inference.} For style transfer, the Stage-2 content LoRA of $x_c$ is combined with the style residual $\Gs(x_s)-\Gs(x_c)$ into a single LoRA, $\Delta = \beta\,\Gc(x_c) + \lambda\,[\Gs(x_s)-\Gs(x_c)]$, with $x_c$ given as reference tokens. Applied alone, the Stage-1 content LoRA reproduces the subject and layout (\emph{Content Only}).}
    \label{fig:overview}
\end{figure*}

Given a content image $x_c$ and a style image $x_s$, our goal is to transfer the appearance of $x_s$ while preserving the subject and spatial structure of $x_c$. LoRAception predicts image-specific content and style LoRAs rather than optimizing an adapter for each reference (\cref{fig:overview}). Our framework consists of a dual-purpose hypernetwork, a two-stage procedure for learning content adaptations, and a residual rule for composing the predicted LoRAs. Stage~1 learns content prediction without native image-reference conditioning, while Stage~2 adapts the predictor to complement FLUX.2's reference-conditioning pathway used in our main style-transfer setting.

\subsection{A content predictor from a style hypernetwork}
\label{sec:dualview}

Let $\Gs$ denote the pretrained i2L style predictor (\cref{eq:i2l}). We introduce content-specific parameters $\psi$ to obtain
\begin{equation}
  \Gc(x)=H_{\phi,\psi}\big(e(x)\big).
  \label{eq:gc}
\end{equation}
The content pathway uses trainable query embeddings and rank-64 LoRA adapters within the hypernetwork transformer and decoder heads. The pretrained hypernetwork weights and original queries remain unchanged, so disabling the content-specific parameters recovers the original style predictor $\Gs$. Both modes share the frozen SigLIP2 encoder and predict rank-$r$ LoRAs for the same FLUX.2 layers.

The content-specific parameters total $92.7$\,M, with their projection-level placement detailed in \supp. We initialize the content queries from the pretrained style queries and set the LoRA up-projections to zero, making $\Gc$ and $\Gs$ identical at initialization. During training, only $\psi$ is updated; the pretrained style pathway and FLUX.2 remain frozen.

\subsection{Stage 1: Content prediction by self-reconstruction}
\label{sec:objective}
We first train $\Gc$ to encode image-specific content without relying on native reference-image conditioning. Given a training image $x$, the hypernetwork predicts $\Gc(x)$, which adapts FLUX.2 to reconstruct the latent of $x$ under a fixed, content-agnostic prompt $\cneutral$ (``An image.''). The generator receives no image-reference tokens, so the predicted LoRA must provide information about the individual image beyond the text prompt. We optimize the flow-matching objective in \cref{eq:fm} using the adapted backbone weights $W+\Gc(x)$.

To encourage spatial fidelity, we additionally supervise the one-step clean-latent estimate $\hat z_0$ (\cref{sec:prelim}), decoded into $\hat x=\mathcal{D}(\hat z_0)$. Let $F(x)\in\mathbb{R}^{N\times D}$ denote the $\ell_2$-normalized patch features of a frozen DINOv2-B/14 encoder~\cite{oquab2024}, and define the patch self-similarity matrix $M(x)=F(x)F(x)^\top$. We match these matrices to preserve relationships among image regions. To retain finer boundaries, we also align mean-centered edge maps $\bar E$ from a frozen TEED edge detector~\cite{soria2023}:
\begin{equation}
  \begin{aligned}
    \mathcal{L}_{\mathrm{SS}} &=
    \frac{1}{N^2}\|M(\hat x)-M(x)\|_F^2,\\
    \mathcal{L}_{\mathrm{E}} &=
    1-\frac{\langle\bar E(\hat x),\bar E(x)\rangle}
    {\|\bar E(\hat x)\|_2\,\|\bar E(x)\|_2}.
  \end{aligned}
  \label{eq:structural_losses}
\end{equation}
The self-similarity loss captures patch-level spatial relationships, while the edge loss encourages alignment of local boundaries. Because the one-step estimate becomes less reliable at higher noise levels, we weight structural supervision by $\omega(\sigma)=\sqrt{\mathrm{SNR}(\sigma)}=(1-\sigma)/\sigma$, giving
\begin{equation}
  \mathcal{L}=\mathcal{L}_{\mathrm{FM}}+
  \omega(\sigma)\big(\gamma_{\mathrm{SS}}\mathcal{L}_{\mathrm{SS}}
  +\gamma_{\mathrm{E}}\mathcal{L}_{\mathrm{E}}\big),
  \label{eq:full}
\end{equation}
where $\gamma_{\mathrm{SS}}=1$ and $\gamma_{\mathrm{E}}=1.5$. Gradients propagate through the frozen VAE decoder and feature extractors, but only the content-specific parameters $\psi$ are updated. This stage requires individual images rather than content-style training pairs and yields content LoRAs that can guide generation without native reference tokens (\cref{sec:block1}).

\subsection{Stage 2: Learning with image-reference conditioning}
\label{sec:refft}
For content-preserving style transfer, FLUX.2 can additionally receive the content image through its native reference-conditioning pathway. This provides direct access to image-specific information, allowing the predicted content LoRA to complement rather than independently encode the entire reference. We therefore adapt the Stage-1 predictor to this setting. FLUX.2 incorporates reference tokens obtained from the patchified VAE latent of an input image $u$, processed jointly with the noisy image tokens. We write $v_\theta(z_\sigma,\sigma,c;W,u)$ for the corresponding velocity prediction.

Simply supplying $x$ as both the reference image and reconstruction target creates a shortcut: the generator can rely on the reference tokens to reproduce $x$, reducing the need for the predicted content LoRA. To discourage this behavior, we replace the conditioning image with a layout-preserving stylization $u=T(x)$ while retaining $x$ as the reconstruction target. Both the hypernetwork and the native reference-conditioning pathway receive $u$. The reference-conditioned flow-matching objective is
\begin{equation}
  \begin{aligned}
  \mathcal{L}^{\mathrm{ref}}_{\mathrm{FM}}
  =\mathbb{E}\big\|v_\theta(&z_\sigma,\sigma,\cneutral;\\[-2pt]
  &W+\Gc(u),u)-(\epsilon-z_0)\big\|_2^2,\\[-2pt]
  &z_0=\mathcal{E}(x).
  \end{aligned}
  \label{eq:fm_ref}
\end{equation}
We combine this objective with the structural losses in \cref{eq:full}, using the original image $x$ as their target. Since $u$ preserves the layout of $x$ but differs in appearance, copying the reference alone does not recover the target. This encourages the content LoRA to contribute information beyond the reference tokens.

For each training image, we randomly sample one of $K=8$ layout-preserving stylizations at each step. Starting from the Stage-1 predictor, we update only $\psi$, keeping the style predictor and FLUX.2 frozen. The style residual is not used during either training stage. At inference, the original content image $x_c$ replaces the stylized training input in both conditioning pathways. We use the resulting Stage-2 predictor for our main reference-conditioned method, \ours{} (\cref{sec:block2,sec:block3}).

\subsection{Residual composition and inference}
\label{sec:composition}
\label{sec:inference}

Directly adding predicted content and style LoRAs, $\Gc(x_c)+\Gs(x_s)$, can degrade content preservation while producing limited stylization (\supp). We observe that the pretrained style predictor produces weight updates with a dominant component shared across reference images. Writing $\Gs(x)=\bar S+\delta S(x)$, where $\bar S$ denotes the mean predicted weight update over a reference pool, shows that adding $\Gs(x_s)$ introduces this shared component alongside the image-dependent style update. Such an update can interfere with the predicted content adaptation.

We instead compose the content LoRA with a residual between the target-style and content-image style predictions:
\begin{equation}
  \Delta(x_c,x_s)=\beta\,\Gc(x_c)+
  \lambda\big[\Gs(x_s)-\Gs(x_c)\big].
  \label{eq:compose}
\end{equation}
The subtraction operates on the LoRA weight updates, not their individual factors. Since $\Gs(x_s)-\Gs(x_c)=\delta S(x_s)-\delta S(x_c)$, the shared component $\bar S$ cancels exactly. The formulation also satisfies $\Delta(x_c,x_c)=\beta\,\Gc(x_c)$, so the style residual vanishes when both references coincide. The coefficients $\beta$ and $\lambda$ control the content adaptation and residual style strength, respectively. Subtracting the style prediction of an unrelated image produces similar results in our ablations (\supp), suggesting that removing the shared component is an important source of the improvement. We use $\Gs(x_c)$ because it requires no additional reference and preserves the identity property.

All three terms target the same layers and have rank parameter $r$. By \cref{eq:lincomb}, their weighted sum can be implemented exactly as one LoRA with rank parameter $3r$:
\begin{equation}
  \begin{aligned}
  A'_\ell &= [\,A^c_\ell;\,A^s_\ell;\,A^{sc}_\ell\,],\\
  B'_\ell &= [\,\beta B^c_\ell,\;\lambda B^s_\ell,\;
             -\lambda B^{sc}_\ell\,],
  \end{aligned}
  \label{eq:concat}
\end{equation}
where the factors correspond to $\Gc(x_c)$, $\Gs(x_s)$, and $\Gs(x_c)$, respectively. The predicted LoRAs can be cached and reused: $N$ content images and $M$ style images require $2N+M$ hypernetwork predictions for all $NM$ combinations, followed by diffusion sampling for each output.

Following i2L, we apply the composed LoRA only to the conditional branch of classifier-free guidance. In our main setting, the content image $x_c$ is supplied as reference tokens to both branches. Suppressing $z_\sigma$ and $\sigma$ for brevity, inference uses
\begin{equation}
  \begin{aligned}
  \hat v={}&v_\theta(\varnothing;W,x_c)\\
  &+w\big[v_\theta(c;W+\Delta,x_c)
   -v_\theta(\varnothing;W,x_c)\big].
  \end{aligned}
  \label{eq:cfg_lora}
\end{equation}
Sampling starts from noise rather than the content latent. Unless otherwise specified, we use the neutral prompt $c=\cneutral$; class-name and image-caption prompts are evaluated separately. The coefficients $\beta$ and $\lambda$ and other inference settings are provided in \cref{sec:setup}.

%% file: sec/5_experiments.tex
\section{Experiments}
\label{sec:experiments}


\subsection{Experimental setup}
\label{sec:setup}

\paragraph{Data and protocol} Stage 1 uses 9,592 images from OmniStyle-150K~\cite{wang2025omnistyle} and MegaStyle~\cite{gao2026megastyle}, while Stage 2 uses 1,042 OmniStyle content images, each with eight layout-preserving stylizations (\supp). We evaluate on 120 pairs comprising 12 held-out DreamBooth subjects~\cite{ruiz2023dreambooth} and 10 style references. FLUX.2-based methods share the same initial noise for each content image. We report 95\% confidence intervals from 2,000 paired cluster-bootstrap resamples over content images, with complete results in \supp.

\paragraph{Metrics and implementation} We measure content preservation using DINOv2-L similarity (DINO), CLIP image similarity (CLIP-I)~\cite{radford2021clip}, and Depth Anything V2~\cite{yang2024depthv2} depth-map correlation (Depth). Style alignment is evaluated using CSD similarity~\cite{somepalli2024} and Fr\'echet Inception Distance (FID)~\cite{heusel2017fid}, and image quality using the LAION aesthetic predictor~\cite{schuhmann2022laion5b}. We additionally report the overall score (0--5) of a method-blind VLM judge, Qwen3-VL-32B~\cite{qwen3vl}. All metrics are computed at $512^2$. We use FLUX.2-klein-base-4B with 50 Euler steps, guidance scale $w=2$, and composition weights $\beta=0.5$ and $\lambda=3$. Additional metrics and implementation details are provided in \supp.


\subsection{Learning Image-Specific Content}
\label{sec:block1}
\label{sec:baselines}

\begin{figure*}[t]
  \centering
  \includegraphics[width=\textwidth]{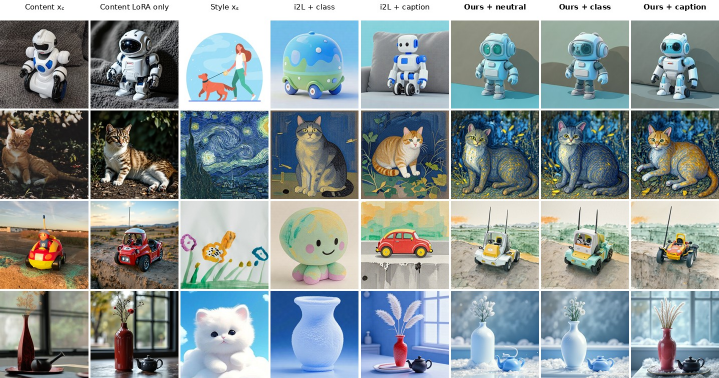}
  \caption{\textbf{Qualitative results without native image-reference conditioning.} Compared with the pretrained i2L style predictor, our Stage-1 content LoRAs better preserve the subject and spatial layout under matched text prompts. Style-free generation further illustrates the image-specific content encoded in the predicted LoRAs.}
  \label{fig:block1}
\end{figure*}

\input{tables/controlled_compact}
We first assess whether Stage-1 content LoRAs encode image-specific information without native reference conditioning. Under matched prompts, our predictor consistently improves content preservation over i2L~\cite{duan2026i2l} (\cref{tab:controlled_compact}). DINO similarity increases from 0.244 to 0.367 with class-name prompts and from 0.444 to 0.529 with captions, with significant improvements across all six content comparisons. Even under a neutral prompt, which provides no content description, the predicted LoRA retains recognizable subject and layout information. The qualitative results in \cref{fig:block1} illustrate these differences. With class-name prompts, i2L produces stylized representations of the object category, whereas our method better preserves the source subject and its spatial arrangement, as seen in the car and cat examples. Style-free generations further demonstrate the image-specific information carried by the predicted LoRAs, although appearance details, such as the color of the vase, are not always preserved.

We further examine whether Stage-1 LoRAs encode image-specific spatial information through a same-class LoRA-swapping study (\supp). With a fixed caption, a blind VLM evaluator recovers 83\% of the target's layout cues using the correct content LoRA, compared with 32\% when using another image's LoRA. This provides direct evidence that the predicted weights encode spatial information beyond the text prompt. Nevertheless, Stage-1 content LoRAs do not faithfully reconstruct the source image on their own, motivating the reference-conditioned training of Stage 2.

\subsection{Reference-Conditioned Style Transfer}
\label{sec:block2}

We next evaluate style transfer when FLUX.2 receives the content image as native reference tokens (\cref{tab:controlled_compact}). Under identical reference conditioning and the same neutral prompt, our method outperforms the pretrained i2L predictor on all three metrics: DINO 0.622 vs. 0.577, Depth 0.934 vs. 0.824, and CSD 0.434 vs. 0.391. With an edit instruction, i2L attains higher DINO (0.681) but lower depth correlation (0.890) and weaker style alignment (CSD 0.347). Increasing the i2L LoRA scale does not close the style gap within the evaluated range (\supp), suggesting that stronger application of the original style LoRA cannot substitute for the proposed composition. Compared with native FLUX.2 editing, which receives both content and style images as references, our method achieves higher DINO similarity (0.622 vs. 0.591) and depth correlation (0.934 vs. 0.871) with comparable style alignment (CSD 0.434 vs. 0.440). Qualitatively, native editing occasionally incorporates scene elements from the style reference rather than transferring appearance alone, whereas our method more consistently retains the content subject while adopting the reference style (\cref{fig:teaser}; additional examples in \supp).

\subsection{Comparison with State-of-the-Art Methods}
\label{sec:block3}

\input{tables/comparison_compact}

\Cref{tab:comparison_compact} compares our method with specialized stylization and editing models, training-free approaches, and methods that train and fuse reference-specific LoRAs. We use released implementations or documented reproductions (\supp). The methods differ in backbones, conditioning, and inference settings. 
No method dominates across all metrics. OmniStyle and CSGO achieve higher style similarity but lower DINO scores than ours, while USO, StyleGallery, and StyleID improve both metrics. Our method attains the second-highest depth correlation (0.934) and highest mean LAION aesthetic score (5.64), with competitive CLIP-I similarity (0.721). 
Importantly, our approach offers a distinct advantage. Content and style LoRAs are predicted independently, without per-reference fitting or pair-specific optimization, and can therefore be cached, reused, and recombined across arbitrary content-style pairings through a simple weight-space operation. Complementing these metrics, the method-blind Qwen3-VL-32B evaluation assigns LoRAception an overall style-transfer score of 4.18/5, the third-highest mean among 15 methods, with detailed dimension-wise results and confidence intervals provided in \supp.


\subsection{Ablations and Analysis}
\label{sec:ablation}

\input{tables/ablation_compact}


\Cref{tab:ablation_compact} isolates the contributions of content prediction, reference conditioning, and residual composition. Removing the content LoRA lowers DINO from 0.622 to 0.529 and depth correlation from 0.934 to 0.731, while leaving style alignment unchanged. Replacing it with the mean prediction over unrelated images also reduces DINO (to 0.578), demonstrating the importance of image-specific content adaptation. Reference conditioning remains essential, removing the reference tokens reduces DINO to 0.021. Without the style residual, the output largely retains the original appearance (CSD 0.128). Adding the style LoRA directly collapses the output (DINO 0.042, CSD 0.127). Replacing the Stage-2 content LoRA with its Stage-1 counterpart raises DINO to 0.671 but lowers depth correlation to 0.840 and CSD to 0.419. We therefore use the Stage-2 content LoRA, which trades a lower DINO for better geometry preservation and stronger style alignment.

We also examine the mechanism behind residual composition. Across a pool of 65 images, the mean style prediction accounts for 96.6\% of the average squared norm of predicted weight updates, indicating a dominant shared component. Moreover, on a separate development set, subtracting the style prediction of an unrelated image performs similarly to subtracting that of the content image (\supp). These observations suggest that the principal benefit of residual composition comes from canceling the shared component of predicted style updates, rather than explicitly disentangling source and target styles.

%% file: tables/controlled_compact.tex
\begin{table}[t]
\centering
\small
\setlength{\tabcolsep}{4pt}
\caption{\textbf{Controlled comparisons on 120 content-style pairs.} Top: without reference tokens, our rows use the Stage-1 content LoRA ($\beta=1$, $\lambda=5$). Bottom: with the content image as reference tokens, our row uses the Stage-2 content LoRA ($\beta=0.5$, $\lambda=3$); FLUX.2 editing receives both images as references. DINO and Depth measure content preservation, CSD style alignment. Full results in \supp.}
\label{tab:controlled_compact}
\begin{tabular}{llccc}
\toprule
Method & Prompt & DINO$\uparrow$ & Depth$\uparrow$ & CSD$\uparrow$ \\
\midrule
\multicolumn{5}{l}{\textit{No reference tokens}} \\
i2L & neutral & .020 & .214 & .527 \\
Ours (Stage 1) & neutral & .231 & .708 & .505 \\
\addlinespace[2pt]
i2L & class & .244 & .421 & .496 \\
Ours (Stage 1) & class & .367 & .693 & .470 \\
\addlinespace[2pt]
i2L & caption & .444 & .640 & .424 \\
Ours (Stage 1) & caption & .529 & .717 & .406 \\
\midrule
\multicolumn{5}{l}{\textit{With content reference}} \\
Ours (Stage 2) & neutral & .622 & .934 & .434 \\
i2L + reference & neutral & .577 & .824 & .391 \\
i2L + reference & edit instruction & .681 & .890 & .347 \\
FLUX.2 editing & edit instruction & .591 & .871 & .440 \\
\bottomrule
\end{tabular}
\end{table}

%% file: tables/comparison_compact.tex
\begin{table*}[t]
\centering
\small
\setlength{\tabcolsep}{6pt}
\caption{\textbf{Comparison with the existing content-preserving style transfer methods.} DINO, CLIP-I and Depth measure content preservation. CSD and FID measure style alignment. LAION measures image quality. VLM is the overall score (0--5) of a method-blind Qwen3-VL-32B judge. Methods follow their released implementations, but differ in backbones, conditioning, resolution, and reference data. Additional metrics and implementation details are provided in \supp.}
\label{tab:comparison_compact}
\begin{tabular}{l ccccccc}
\toprule
Method & DINO$\uparrow$ & CLIP-I$\uparrow$ & Depth$\uparrow$ & CSD$\uparrow$ & FID$\downarrow$ & LAION$\uparrow$ & VLM$\uparrow$ \\
\midrule
Ours & .622 & .721 & .934 & .434 & 295 & 5.64 & 4.18 \\
\midrule
\multicolumn{8}{l}{\emph{Specialized stylization and general editing}} \\
OmniStyle~\cite{wang2025omnistyle} & .585 & .669 & .936 & .475 & 296 & 5.23 & 4.08 \\
StyleExpert~\cite{styleexpert2026} & .594 & .749 & .869 & .403 & 289 & 5.49 & 3.91 \\
CSGO~\cite{xing2024csgo} & .571 & .682 & .933 & .466 & 303 & 5.29 & 3.91 \\
USO~\cite{wu2025uso} & .668 & .718 & .848 & .451 & 304 & 5.56 & 4.58 \\
Qwen-Image-Edit~\cite{wu2025qwenimage} & .482 & .675 & .813 & .293 & 299 & 5.43 & 3.46 \\
\multicolumn{8}{l}{\emph{Inversion and sampling-time intervention or optimization}} \\
StyleGallery~\cite{stylegallery2026} & .644 & .747 & .926 & .446 & 290 & 4.94 & 3.61 \\
StyleID~\cite{chung2024styleid} & .658 & .718 & .933 & .530 & 335 & 5.20 & 4.08 \\
AttentionDistillation~\cite{zhou2025attentiondistillation} & .470 & .664 & .860 & .600 & 259 & 4.91 & 3.59 \\
StyleSSP~\cite{xu2025stylessp} & .571 & .688 & .923 & .561 & 306 & 5.15 & 4.20 \\
\multicolumn{8}{l}{\emph{Per-reference LoRA fitting and fusion}} \\
B-LoRA~\cite{frenkel2024blora} & .420 & .616 & .701 & .525 & 263 & 4.91 & 3.43 \\
K-LoRA~\cite{ouyang2025klora} & .531 & .689 & .601 & .336 & 296 & 5.24 & 3.46 \\
ZipLoRA~\cite{shah2024ziplora} & .367 & .634 & .463 & .522 & 252 & 5.31 & 3.27 \\
CRAFT-LoRA~\cite{li2026craftlora} & .404 & .626 & .573 & .519 & 276 & 5.56 & 3.50 \\
SplitFlux~\cite{yang2026splitflux} & .772 & .834 & .878 & .232 & 307 & 5.25 & 3.08 \\
\bottomrule
\end{tabular}
\end{table*}

%% file: tables/ablation_compact.tex
\begin{table}[t]
\centering
\small
\setlength{\tabcolsep}{4pt}

\caption{\textbf{Ablation of the proposed components on 120 content-style pairs.} Removing the content LoRA reduces content preservation, and replacing it with an image-independent average also lowers fidelity. Without reference tokens content is lost, without the style residual the output keeps the photograph's appearance, and adding the style LoRA without the residual collapses the output. All variants use the neutral prompt, $\beta=0.5$ and $\lambda=3$. Full results and visualizations are in \supp.}

\label{tab:ablation_compact}
\begin{tabular}{l ccc}
\toprule
Variant & DINO$\uparrow$ & Depth$\uparrow$ & CSD$\uparrow$ \\
\midrule
Ours (full) & .622 & .934 & .434 \\
No content LoRA & .529 & .731 & .434 \\
Mean content LoRA & .578 & .911 & .452 \\
Stage-1 content LoRA & .671 & .840 & .419 \\
No reference tokens & .021 & .331 & .531 \\
No style residual & .888 & .990 & .128 \\
Direct LoRA addition & .042 & .614 & .127 \\
\bottomrule
\end{tabular}
\end{table}

%% file: sec/6_conclusion.tex
\section{Conclusion}
\label{sec:conclusion}
We introduced LoRAception, a framework for predicting and composing image-specific content and style LoRAs without per-reference optimization. By extending a pretrained style-LoRA hypernetwork with a switchable content pathway, we showed that predicted weight updates can encode subject and spatial structure beyond text prompts. Combined with a residual style adaptation, these content LoRAs enable controllable stylization while complementing native image-reference conditioning. Our results demonstrate the potential of feed-forward hypernetworks to represent content and style as reusable, composable model adaptations.
Our approach remains limited by the fidelity of predicted content LoRAs and the capabilities of the pretrained style predictor. While competitive, it does not consistently outperform specialized stylization methods, and its evaluation is restricted to a single backbone. Future work could improve content fidelity, reduce reliance on reference conditioning, and extend the framework to other generative backbones and visual styles.



%% file: sec/7_llm_usage.tex
\section{LLM Usage Statement}
\label{sec:llm_usage}
We used Claude (Anthropic) ~\citep{claude} to assist with refining the manuscript text and code, and Google Deep Review ~\citep{deepreview} to obtain feedback on the manuscript. All AI-assisted content was subsequently reviewed and revised by the authors. The authors take full responsibility for the accuracy and integrity of the final submission.

%% file: sec/X_suppl_arxiv.tex
\renewcommand{\thepage}{S\arabic{page}}
\renewcommand{\theHsection}{supp.\arabic{section}}
\renewcommand{\theHsubsection}{\theHsection.\arabic{subsection}}
\renewcommand{\theHfigure}{supp.\arabic{figure}}
\renewcommand{\theHtable}{supp.\arabic{table}}
\renewcommand{\theHequation}{supp.\arabic{equation}}
\input{sec/X_suppl}

%% file: sec/X_suppl.tex
\clearpage
\setcounter{page}{1}
\maketitlesupplementary
\renewcommand{\thesection}{\Alph{section}}
\renewcommand{\thesubsection}{\thesection\arabic{subsection}}
\setcounter{section}{0}
\renewcommand{\thetable}{S\arabic{table}}
\renewcommand{\thefigure}{S\arabic{figure}}
\renewcommand{\theequation}{S\arabic{equation}}
\setcounter{table}{0}\setcounter{figure}{0}\setcounter{equation}{0}

\section{Implementation details}
\label{sec:supp_impl}

\subsection{Architecture and adapters}

\begin{table}[b]
\centering
\footnotesize
\setlength{\tabcolsep}{3pt}
\begin{tabular*}{\columnwidth}{@{\extracolsep{\fill}}llr@{}}
\toprule
Adapter group & Form & Parameters \\
\midrule
Content queries & $1280\times1536$ table & 1,966,080 \\
ParallelBlocks & rank 64 on Q, K, V, gate, scale, out & 18,677,760 \\
Decoder heads, $A$ & rank 64 on both linears, 40 heads & 26,214,400 \\
Decoder heads, $B$ & rank 64 on both linears, 40 heads & 45,875,200 \\
\midrule
Total & & 92,733,440 \\
\bottomrule
\end{tabular*}
\caption{\textbf{Trainable parameters of the content pathway.} The content queries are initialized from the pretrained style queries, and the LoRA adapters of the ParallelBlocks and decoder heads have zero-initialized up-projections, so that $\Gc=\Gs$ at initialization. The style pathway and FLUX.2 remain frozen.}
\label{tab:adapters}
\end{table}

\paragraph{Target layers}
i2L predicts one LoRA of rank $r=\genrank$ for each of the 40 target layers of FLUX.2-klein-base-4B, namely \texttt{to\_qkv\_mlp\_proj} ($3072\to27648$) and \texttt{to\_out} ($12288\to3072$) of each of the 20 single-stream blocks. The double-stream blocks receive no LoRA. Each LoRA is applied as $y=W_\ell x+B_\ell A_\ell x$. The ParallelBlocks of the hypernetwork have width 1536 and 24 heads. Their fused input projection produces Q, K and V (1536 each) and gate and scale (4608 each), and their output projection maps $6144\to1536$.

\paragraph{Content pathway}
The content-specific parameters $\psi$ act on the three stages of i2L (\cref{sec:prelim}). First, a separate table of content queries, initialized from the style queries, determines what each target layer reads from the image tokens. Second, each ParallelBlock receives rank-64 LoRAs on the Q, K, V, gate and scale slices of its fused input projection and on its output projection, which changes how the queries attend to the image tokens. Third, both linear layers of all 80 decoder heads receive rank-64 LoRAs, which changes how the aggregated tokens are decoded into $A_\ell$ and $B_\ell$. Together these parameters total $92.7$\,M (\cref{tab:adapters}). Disabling them recovers the original style predictor $\Gs$.

\subsection{Training data}
\label{sec:supp_setup}

\paragraph{Datasets}
Stage~1 uses $9{,}592$ images, namely $1{,}042$ content images from OmniStyle-150K~\cite{wang2025omnistyle} and $8{,}550$ MegaStyle images~\cite{gao2026megastyle}, each serving as its own reconstruction target. A further $508$ images, split by content identity, are held out to monitor training. Stage~2 uses the $1{,}042$ OmniStyle content images with eight layout-preserving stylizations each (\cref{sec:supp_stage2}). No DreamBooth image is used for training.

\paragraph{Preprocessing}
Each training image is resized to $512\times512$ without cropping and encoded by the VAE to obtain the target latent. For SigLIP2, the same image is resized to $384\times384$ without cropping and normalized with mean and standard deviation 0.5. No augmentation is used.

\subsection{Stage 1 training}

\paragraph{Losses}
The noise level is drawn uniformly from $[0,1]$ and mapped to the 1000 training timesteps of the scheduler without a resolution-dependent shift, and the flow-matching loss is the unweighted mean squared error of \cref{eq:fm}. The smallest noise level of the scheduler is $\sigma=10^{-3}$, so the weight $\omega(\sigma)=(1-\sigma)/\sigma$ of \cref{eq:full} is at most $999$. For $\mathcal{L}_{\mathrm{SS}}$, $\hat x$ and $x$ are resized to $518^2$ (bicubic, with antialiasing) and normalized with the ImageNet statistics before DINOv2-B/14. The TEED~\cite{soria2023} edge maps of the targets (MTEED checkpoint) are precomputed at $512^2$ without blurring.

\paragraph{Optimization}
The prompt is always the content-agnostic prompt $\cneutral$ (``An image.''). We train with AdamW (learning rate $10^{-4}$, constant, without warm-up, weight decay $0.01$) and an effective batch of 16 (batch 1 per GPU on four NVIDIA A40 GPUs with 4 accumulation steps, about 600 steps per epoch). Gradients are clipped at norm 1.0, and FLUX.2 runs in bf16 mixed precision with gradient checkpointing. We use the checkpoint after 100 epochs, which takes 66.5 hours.

\subsection{Stage 2 training}
\label{sec:supp_stage2}

\paragraph{Stylized inputs}
The stylizations $u=T(x)$ are OmniStyle-150K renders of the $1{,}042$ OmniStyle training contents. For each content, eight of its stylizations are drawn at random and used as training inputs.

\paragraph{Optimization}
Stage~2 starts from the Stage-1 weights and trains for 8 epochs (2,088 optimizer steps, effective batch 4 on one A40 GPU, about 3 hours) with the reference-conditioned objective of \cref{eq:fm_ref} and the structural losses of \cref{eq:full}, computed against the original image. The prompt and optimizer settings are those of Stage~1. We write $\Gc^{(1)}$ and $\Gc^{(2)}$ for the content predictor after Stage~1 and Stage~2 when the distinction matters.

\subsection{Inference}
\label{sec:supp_inference}

\paragraph{Reference tokens}
The content image is resized to $512^2$, encoded by the VAE and patchified into 1024 reference tokens with temporal position offset 10. The reference tokens are never noised. They are present in both guidance branches, and the composed LoRA acts on all tokens of the conditional branch, including the reference tokens (\cref{eq:cfg_lora}).

\paragraph{Sampling}
We generate at $512^2$ using the FLUX.2 pipeline sampler with 50 Euler steps, $\sigma$ spaced linearly from 1 to $1/50$ and shifted by the resolution-dependent exponential schedule of the pipeline, and guidance scale $w=2$. Within each comparison, all FLUX.2-based methods and ablations share the initial noise of each content. The negative prompt is empty, and the unconditional branch uses the frozen backbone without any LoRA. For both content and style prediction, the hypernetwork receives the square reference image resized to $384^2$.

\section{Evaluation protocol}
\label{sec:supp_eval}

\subsection{Evaluation set}

\begin{table*}[t]
\centering
\footnotesize
\setlength{\tabcolsep}{3pt}
\begin{tabular*}{\textwidth}{@{\extracolsep{\fill}}llp{0.66\textwidth}@{}}
\toprule
Content & Class name & Automatic caption \\
\midrule
backpack\_dog & backpack & A beige dog-themed backpack with blue trim and pink tongue rests on a black desk near a window overlooking city buildings. \\
bear\_plushie & stuffed animal & A brown teddy bear with a blue hat and ``Get Well!'' tag sits centered on a large grey rock outdoors. \\
can & can & A blue and yellow Transatlantic IPA beer can with whale graphic, resting on a concrete block, centered in the frame. \\
cat & cat & An orange tabby cat with white paws rests on leafy ground, positioned centrally in the frame. \\
clock & clock & A hand holds a yellow vintage alarm clock with twin bells, centered against a plain light grey background. \\
dog2 & dog & A fluffy orange Chow Chow dog with a black tongue stands centered on a muddy path in a forest. \\
dog3 & dog & A fluffy white poodle stands alert on dirt ground, positioned centrally in the frame, with curly fur and a tag visible. \\
duck\_toy & toy & A bright yellow rubber duck with orange beak rests centered on textured black and teal gravel surface. \\
rc\_car & toy & A red and yellow toy car with a driver, resting on a weathered concrete ledge, positioned centrally in the foreground. \\
robot\_toy & toy & A white toy robot with blue accents and black wheels sits centered on a grey textured couch cushion. \\
vase & vase & A tall red vase with crackled glaze and dried grasses stands centered on a tray beside a black teapot near a window. \\
wolf\_plushie & stuffed animal & A grey and white plush husky with red collar rests on a large rock, positioned centrally in the foreground. \\
\bottomrule
\end{tabular*}
\caption{\textbf{Evaluation contents.} The first image of each of the 12 DreamBooth subjects, with the class name used in the class-name prompt ``A photo of a \{class\}.'' and the automatic caption used as the caption prompt.}
\label{tab:supp_contents}
\end{table*}

\Cref{tab:supp_contents} lists the 12 content images with their class names and captions. The 10 style references are eight MegaStyle images (fluffy 3D render, cubist portrait, cute illustration, child's painting, neoclassical painting, pixel art, Van Gogh and watercolor) and two further images, a flat vector illustration and a pen sketch.

\paragraph{Automatic content caption}
Captions are generated once per content image with Qwen3-VL-8B-Instruct (greedy decoding, at most 60 tokens) from a $512^2$ center crop, using the instruction \emph{``Describe this photo for an image generator in ONE sentence of at most 25 words. Name the main subject (object type, colours, distinctive parts), what it rests on or stands in, and where it is in the frame (e.g.\ centred, left, close-up). Do not mention photography style, lighting quality, or art style.''}

\subsection{Metrics and statistics}

Outputs and references are center-cropped to a square, resized to $512^2$ (bicubic) and then to the input resolution of each metric.

\paragraph{Content metrics}
The main paper reports three content metrics between the output and $x_c$. DINO is the cosine similarity of the DINOv2-L class tokens after the final layer normalization at $224^2$, CLIP-I is the cosine similarity of the OpenAI CLIP ViT-L/14 image embeddings at $224^2$, and Depth is the Pearson correlation of the relative Depth Anything V2 (small) predictions, computed at the default input size of the model and resized to $256^2$. Here we additionally report the DreamSim distance~\cite{fu2023dreamsim} and the LPIPS distance~\cite{zhang2018lpips} with the AlexNet backbone at $256^2$. We also report Edge-F1, for which both grayscale images are blurred with a $3\times3$ Gaussian, Canny edges are extracted with thresholds at $0.67$ and $1.33$ times the median intensity, and precision and recall are computed with a 3-pixel tolerance.

\paragraph{Style metrics}
The main paper reports two style metrics between the output and $x_s$. CSD is the cosine similarity of the style embeddings of the released CSD ViT-L/14 model at $224^2$, and FID is the Fr\'echet distance between the Inception-v3 pool3 features (pytorch-fid implementation) of the 120 outputs and of their 120 paired style references. With 120 outputs and 10 distinct style images, FID is biased upward and is not comparable with FIDs reported in other work. Here we additionally report CLIP-S and DINO-S, the cosine similarities of the CLIP ViT-L/14 and DINOv2-L embeddings of the output and $x_s$.

\paragraph{Image quality}
LAION is the score of the LAION improved aesthetic predictor (sac+logos+ava1-l14-linearMSE) on L2-normalized CLIP ViT-L/14 embeddings.

\paragraph{Statistics}
We report 95\% percentile confidence intervals from a cluster bootstrap over the 12 contents with 2,000 resamples. Each resample draws 12 contents with replacement and keeps all 10 pairs of every drawn content. FID is computed over the whole set and has no interval. The intervals of individual rows overlap because the contents differ in difficulty, so comparisons between two methods are paired. For each content--style pair, we take the difference between the two methods and bootstrap its mean over contents. Comparisons at the same CSD or at the same DINO interpolate our $\lambda$ curve at the CSD or DINO of the other method, within each bootstrap resample.

\subsection{VLM judge protocol}
\label{sec:supp_vlm}

For \cref{tab:vlm_judge} and the VLM column of \cref{tab:comparison_compact}, each output is scored independently by Qwen3-VL-32B-Instruct~\cite{qwen3vl} (bf16, greedy decoding, at most 400 new tokens). The judge receives the content image, the style reference and the output, each center-cropped to $512^2$ and preceded by the labels \emph{Image 1 (CONTENT)}, \emph{Image 2 (STYLE)} and \emph{Image 3 (OUTPUT)}, and it never sees the method name. It first describes the three images in one sentence each and then returns integer scores from 0 to 5 for six dimensions. The full prompt is given in \cref{fig:vlm_prompt}. All 1,800 outputs (15 methods $\times$ 120 pairs) were parsed successfully.

\subsection{User study protocol}
\label{sec:supp_userstudy_protocol}
We conducted a two-alternative forced-choice user study with 12 university students. It compares our method with the six baselines that have the highest overall VLM score (\cref{tab:vlm_judge}), namely USO, StyleSSP, OmniStyle, StyleID, CSGO and StyleExpert, where the last two share the fifth score. Each trial shows the content photo, the style reference and the outputs of our method and of one baseline for the same pair, in random order as A and B. The outputs are those of \cref{tab:comparison_compact}. Participants choose which output better matches the style of the reference, which better preserves the content of the photo, and which is the better stylization overall. Each participant answers 40 trials drawn from the 720 comparisons (6 baselines $\times$ 120 pairs), shown in random order, and three attention checks in which one option is an unmodified copy of the content photo. All participants passed the checks. Before the trials, participants were told that the study is voluntary and anonymous, that no personal data is recorded and that their answers will be used for academic research, and each of them explicitly agreed to take part.

\section{Compared methods}
\label{sec:supp_baselines}

\subsection{Common protocol}
Every method receives the same 120 pairs, with content and style center-cropped to a square. i2L and FLUX.2 editing use their official weights in our sampler (\cref{sec:supp_inference}). i2L applies the style LoRA $1.5\,\Gs(x_s)$ with guidance $w=2$. Without reference tokens it uses the neutral, class-name or caption prompt, and with the content image as reference tokens it uses our neutral prompt or the edit instruction ``Redraw image 1. Keep the subject, pose and composition of image 1.'' FLUX.2 editing receives $x_c$ and $x_s$ as two reference images, in this order, with the instruction ``Redraw image 1 in the artistic style of image 2. Keep the subject, pose and composition of image 1.'', 50 steps and guidance $w=4$. All other methods use their official code unless otherwise stated. The specialized stylization models and the inversion-based methods receive $x_c$ and $x_s$ without style words and use the settings of their inference scripts.

\subsection{Specialized stylization and general editing}

\paragraph{OmniStyle and StyleExpert} (official weights). OmniStyle~\cite{wang2025omnistyle} runs on FLUX.1-dev with 25 steps, guidance 4 and $1024^2$. StyleExpert~\cite{styleexpert2026} runs on FLUX.1-Kontext-dev with 28 steps, guidance 3.5 and $1024^2$, with the instruction ``Generate an image using the object from IMG1 in the style of IMG2''.

\paragraph{CSGO~\cite{xing2024csgo}} (official weights) runs SDXL with the tile ControlNet (scale 0.6) at $1024^2$, a BLIP caption of $x_c$ as prompt with the negative prompt of its repository, content scale 0.5, style scale 1.0, CFG 10 and 50 steps.

\paragraph{USO~\cite{wu2025uso}} (official weights, FLUX.1-dev, $1024^2$) runs in the layout-preserving mode of its inference script, with $x_c$ as the subject reference, $x_s$ through its SigLIP style encoder, an empty prompt, 25 steps and guidance 4.

\paragraph{Qwen-Image-Edit~\cite{wu2025qwenimage}} (official weights, Qwen-Image-Edit-2511) receives $x_c$ and $x_s$ as two input images with the instruction ``Redraw image 1 in the artistic style of image 2. Keep the subject, pose and composition of image 1.'' It uses the sampler settings of its model card, with 40 steps and a true CFG scale of 4 with an empty negative prompt, at $1024^2$.

\subsection{Inversion and sampling-time intervention or optimization}

\paragraph{StyleGallery~\cite{stylegallery2026}} (official weights) runs on Stable Diffusion 1.5 at $512^2$ with depth guidance and 150 steps.

\paragraph{StyleID~\cite{chung2024styleid}} (official weights) runs Stable Diffusion 1.4, the checkpoint of its README, at $512^2$ with an empty prompt, 50 DDIM inversion and sampling steps, query preservation 0.75, attention temperature 1.5, attention layers 6--11 and initial-latent AdaIN.

\paragraph{AttentionDistillation~\cite{zhou2025attentiondistillation}} follows the style-transfer setting of its notebook. It runs Stable Diffusion 1.5 at $512^2$ with an empty prompt and optimizes the latent, initialized from the content latent, for 200 steps with learning rate 0.05, content weight 0.25 and the self-attention layers of the repository default.

\paragraph{StyleSSP~\cite{xu2025stylessp}} follows its inference script. It runs SDXL at $1024^2$ with a BLIP-2 caption of $x_c$ as prompt, 50-step DDIM inversion guided by IP-Adapter-Instruct embeddings and frequency manipulation of the inverted latent as the starting point. Generation uses the tile and canny ControlNets (scales 0.25 and 0.40), the IP-Adapter style reference, 50 UniPC steps and CFG 5.

\subsection{Per-reference LoRA fitting and fusion}

Each fusion method fits LoRAs to the 12 contents and 10 styles with the settings of its paper. The SDXL methods sample with 50 Euler steps, CFG 5 and $1024^2$. SplitFlux samples on FLUX.1-dev with 50 steps, guidance 3.5 and $512^2$. Following their papers, ZipLoRA and K-LoRA train their content LoRAs on the 4--6 DreamBooth photos of each subject. B-LoRA, CRAFT-LoRA and SplitFlux, like our method, receive the single evaluation photo.

\paragraph{B-LoRA~\cite{frenkel2024blora}} (official code) uses rank 64, learning rate $5\cdot10^{-5}$ and 1000 steps. The content B-LoRA is applied to \texttt{up\_blocks.0.attentions.0} and the style B-LoRA to \texttt{up\_blocks.0.attentions.1}, with the prompt ``A [c] in [s] style''.

\paragraph{ZipLoRA~\cite{shah2024ziplora}} (public reimplementation, no official code) trains rank-64 LoRAs with Adam, learning rate $5\cdot10^{-5}$ and 1000 steps at $1024^2$, with the content prompt ``a sbu [class]'' and the style prompt ``[object] in the [style name] style''. The mergers are trained for 100 steps with similarity weight 0.01 and learning rate 0.01. The merger-similarity term of the reimplementation collapses both mergers at this learning rate, so we use the per-layer absolute cosine described in the paper.

\paragraph{K-LoRA~\cite{ouyang2025klora}} (official code) reuses the ZipLoRA LoRAs, as in its paper, with its default schedule parameters 1.5 and 0.5.

\paragraph{CRAFT-LoRA~\cite{li2026craftlora}} (official code). The released objective of its rank-constrained backbone stage is a placeholder, and the maintainer states in issue~\#1 of the official repository that this code is no longer available. We therefore run the setting ``w/o Rank-FT'' of its ablation. The content and style LoRAs (rank 64, SDXL, 1000 steps) are trained only on the layers that its content/style split assigns to them and are fused by its per-step guidance with weight 4.

\paragraph{SplitFlux~\cite{yang2026splitflux}} (official code, FLUX.1-dev) uses the training script and merger of its repository with the split of the single-stream blocks into content and style blocks from its paper, and our pipeline reproduces the example released by the authors. All inputs in the paper and the repository are illustrations. The method behaves as published on illustrated contents but reproduces our photographs with little style (\cref{fig:supp_splitflux}). With the 10 style references and the anime cat of the repository as contents (100 pairs), it reaches CSD $0.414$ at DINO $0.685$, whereas with our 120 photographs it reaches CSD $0.232$ at DINO $0.772$. Scaling the style blocks from $\times1.1$ to $\times5$ only tints the photograph and then degrades it into noise. We therefore report SplitFlux as reproduced, as a content-heavy baseline on photographs.

\section{Full quantitative results}
\label{sec:supp_results}

\Cref{tab:main_ci,tab:main_ci_style} report the content and style metrics of every method in \cref{tab:controlled_compact,tab:comparison_compact} with 95\% confidence intervals. They complement \cref{sec:block1,sec:block2,sec:block3} of the main paper.

\input{tables/main_ci}

\subsection{Scaling the i2L LoRA}

\input{tables/i2l_scale}

With the content image as reference tokens, raising the scale of the i2L style LoRA does not reach the style alignment of our composition (\cref{tab:i2l_scale}). Its CSD is highest at $\alpha=1.0$ and $1.5$ ($0.395$ and $0.391$, compared with $0.434$ for ours). At $\alpha=2.5$, the output returns to a degraded photographic appearance (CSD $0.164$, Depth $0.958$), and at $\alpha\geq3.5$ it degrades to noise (DINO $\leq0.025$).

\subsection{VLM judge results}

\input{tables/vlm_judge}

\Cref{tab:vlm_judge} reports the scores of all 15 methods on the 120 pairs (\cref{sec:supp_vlm}). Our method receives an overall score of 4.18, after USO (4.58) and StyleSSP (4.20). The per-method intervals of StyleSSP, OmniStyle, StyleID and StyleExpert overlap with ours. The dimensions reflect the trade-offs of \cref{tab:comparison_compact}. Our image quality (4.72) equals that of USO, and our style--content separation (4.96) is close to the maximum, while our style fidelity (3.63) ranks 10th of 15. SplitFlux preserves the layout best (4.83) but transfers little style (1.47).

\subsection{User study results}
\label{sec:supp_userstudy}

\input{tables/user_study}

\Cref{tab:user_study} reports the share of votes for our method in the user study of \cref{sec:supp_userstudy_protocol}. Pooled over the six baselines, our method receives 51.5\% of the style, 51.7\% of the content and 50.6\% of the overall votes, none of which differs significantly from 50\% (two-sided $z$-test, normal approximation to the binomial, $p\geq0.46$). Against individual baselines, it is preferred over StyleExpert in style (65.8\%, $p=0.005$) and less often than StyleSSP overall (39.0\%, $p=0.047$). Neither difference remains significant after a Bonferroni correction for the 18 tests.

\section{LoRA-swapping study}
\label{sec:supp_content_source}
\label{sec:content_source}

This study supports \cref{sec:block1} of the main paper, which states that Stage-1 content LoRAs encode image-specific spatial information beyond the text prompt. With a caption and without reference tokens, the content reaches the generator through both the text and the content LoRA. To separate the two, we render 20 targets $x_i$, forming 10 same-class pairs $(x_i,x_j)$ from DreamBooth and Subjects200K~\cite{tan2024ominicontrol}, with the Stage-1 content LoRA of the target $\Gc^{(1)}(x_i)$, that of its pair $\Gc^{(1)}(x_j)$ or no content LoRA, under the neutral prompt or the caption of $x_i$ and with three seeds per condition. In the styled conditions, the style residual $\lambda[\Gs(x_s)-\Gs(x_i)]$ with $\lambda=5$ is the same in every row, so that only the content LoRA changes.

We report $m=\mathrm{DINO}(y,x_i)-\mathrm{DINO}(y,x_j)$, which is positive when the output $y$ resembles the target more than its pair, and the fraction of the cues of $x_i$ found by a blind judge. For each target, three identity cues and two layout cues were written before rendering. Qwen3-VL-8B sees only the output and the ten cues of the target and its pair in a shuffled order, and answers yes or no to each cue with the instruction \emph{``Look at the image and judge each statement independently. Answer `yes' only if the statement is clearly true for what is visible in this image (ignore the art style or rendering style), otherwise `no'.''} On the reference images themselves, it accepts 92\% and 100\% of the identity and layout cues of the target, and 22\% and 3\% of those of its pair.

\input{tables/content_source}

\Cref{tab:content_source} gives the results, and \cref{fig:content_source} shows examples without style. Without a caption, swapping the content LoRA turns the output into the pair image, and $m$ changes in the same direction for all 20 targets. The content LoRA alone carries 78\% of the layout cues and 58\% of the identity cues. With the caption, the correct content LoRA raises the layout cues from 53\% to 83\% but the identity cues only from 74\% to 83\%. Identity thus comes mainly from the text and layout from the content LoRA. Under the style residual, the identity carried by the content LoRA erodes. With the neutral prompt, the difference in $m$ between the correct and the swapped content LoRA shrinks from $0.58$ to $0.16$ (pixel art) and $0.27$ (Van Gogh), and with the caption only from $0.27$ to $0.17$ and $0.23$. This weakness of the Stage-1 content LoRA motivates giving the content image as reference tokens and the reference-conditioned training of Stage~2 (\cref{sec:refft}).

\section{Ablations}
\label{sec:supp_ablation}

\subsection{Components}

Our method combines three components, namely the predicted content LoRA, the content image as reference tokens and the style residual. To measure what each of them contributes, we remove or replace one component at a time and keep everything else fixed. All variants use the neutral prompt and the same initial noise for each content.

\paragraph{Variants}
We write $R=\lambda\,[\Gs(x_s)-\Gs(x_c)]$ for the style residual with $\lambda=3$ and use $\beta=0.5$. \Cref{tab:ablation} lists each variant with the LoRA $\Delta$ it samples with, whether the content image is given as reference tokens, and its metrics. In (v), $x_j$ are 24 other images, and (viii) and (ix) apply the content LoRA at weight 1 without residual. \Cref{fig:ablation} shows the variants qualitatively.

\input{tables/ablation}

\paragraph{Reference tokens (ii, viii, ix)}
The reference tokens carry most of the identity and geometry. Without them, our composition loses the content (DINO $0.021$, Depth $0.331$), and the Stage-2 content LoRA alone reconstructs little of the image (DINO $0.194$). The Stage-1 content LoRA alone preserves more of the content (DINO $0.537$, Depth $0.766$). Stage~2 is trained with the reference present, so its content LoRA learns to complement the reference tokens rather than to reproduce the image on its own.

\paragraph{Stage 2 (iii)}
With the reference tokens, the Stage-1 content LoRA changes DINO by $+0.050$ $[-0.003, 0.099]$ and Depth by $-0.095$ $[-0.178, -0.035]$, and its CSD does not differ significantly. Stage~2 therefore mainly improves depth preservation. A control trained to reconstruct the clean image from itself with the reference present turns the content LoRA into a copy signal (DINO $0.96$ and CSD $0.15$ at $\beta=1$, $\lambda=5$), which motivates the layout-preserving stylized inputs of Stage~2.

\paragraph{Content LoRA (iv, v)}
Without the content LoRA, the output loses $0.093$ $[0.025, 0.163]$ DINO and $0.203$ $[0.132, 0.270]$ Depth at the same CSD. The content LoRA thus anchors the output to $x_c$ against the style edit, in particular its geometry. The mean content LoRA of 24 other images keeps most of the geometry (Depth $-0.023$ $[-0.061, -0.001]$) but loses identity (DINO $-0.044$ $[-0.083, -0.014]$). Most of the anchoring is therefore shared by all content LoRAs, and the image-specific part adds the identity.

\paragraph{Style residual (vi, vii)}
Without the residual, the output keeps the content and none of the style (CSD $0.128$), so the residual is the only component that carries the style. Direct LoRA addition of $\lambda\,\Gs(x_s)$ instead of the residual collapses the output (DINO $0.042$, CSD $0.127$), because the shared component of the style predictions dominates this update (\cref{sec:supp_analysis}).

\subsection{Residual strength}
\label{sec:supp_tradeoff}

The residual strength $\lambda$ is the single scalar that trades content for style at inference. We sweep $\lambda$ from 0 to 6 with $\beta=0.5$ under the neutral prompt, the class-name prompt and the caption, to show how the output moves between content and style and to motivate the choice of $\lambda=3$.

\paragraph{Effect of $\lambda$}
With the neutral prompt, raising $\lambda$ from 2 to 4 increases CSD from $0.300$ to $0.504$ and lowers DINO from $0.769$ to $0.469$ (\cref{fig:tradeoff}). Beyond $\lambda=4$, CSD stays between $0.493$ and $0.519$, while DINO falls to $0.178$ at $\lambda=6$. We use $\beta=0.5$ and set $\lambda=3$, which lies between the range where content dominates ($\lambda\leq2$, CSD $\leq0.300$) and the range where CSD saturates ($\lambda\geq4$) and gives DINO $0.622$ and CSD $0.434$. \Cref{fig:tradeoff} reports the full curve next to every compared method.

\paragraph{Effect of the prompt}
Describing the content in text does not move the curve towards content, as the class-name and caption curves lie below the neutral one at the same CSD. At $\lambda=3$, the class name gives DINO $0.588$ and CSD $0.411$, and the caption gives DINO $0.707$ and CSD $0.336$, compared with $0.622$ and $0.434$ for the neutral prompt.

\section{Analysis of residual composition}
\label{sec:supp_analysis}

Residual composition subtracts the style prediction of the content image before adding the style LoRA to the content LoRA (\cref{eq:compose}). This section examines why the subtraction is needed, as discussed in \cref{sec:ablation} of the main paper. We first show that the style predictions share a dominant component, and then test whether the benefit comes from removing this shared component or from the specific prediction that is subtracted.

\paragraph{Setup}
The analyses use a set of 50 pairs that is rendered separately from the evaluation, with the Stage-1 content LoRA $\Gc^{(1)}$ at weight 1 and without reference tokens. It combines 10 DreamBooth contents (backpack, bear plushie, can, cat, clock, dog, dog8, fancy boot, red cartoon, vase) with 5 MegaStyle style references (fluffy 3D render, cubist, pixel art, pop art, Van Gogh). We compare each variant with our composition by its CSD difference to our $\lambda$ curve at the same DINO. Norms and cosines of LoRA updates use the Frobenius inner product of the full updates, summed over the target layers $\mathcal{T}$ and computed from the factors as
\begin{equation}
  \begin{aligned}
  \langle\Delta,\tilde\Delta\rangle
  &= \sum_{\ell\in\mathcal{T}}\sum_{i,j}\big[B_\ell^{\top}\tilde B_\ell\big]_{ij}\big[A_\ell\tilde A_\ell^{\top}\big]_{ij},\\
  \|\Delta\| &= \langle\Delta,\Delta\rangle^{1/2}.
  \end{aligned}
  \label{eq:frob}
\end{equation}

\subsection{Shared component of the style predictions}

If the style predictions of different images share a large common update, adding a style LoRA to the content LoRA also adds this common update, regardless of the target style. As in \cref{sec:composition}, we measure this component as the mean prediction $\bar S$ over a reference pool, here 45 MegaStyle style references and 20 DreamBooth photographs.

\input{tables/weight_space}

The shared component dominates the predictions (\cref{tab:weightspace}). It accounts for $96.6\%$ of their squared norm on average and for $93\%$ to $99\%$ in each of the 40 target layers, and every prediction has a cosine similarity of at least $0.94$ with $\bar S$. Writing each prediction as $\Gs(x)=\bar S+\delta S(x)$, a style LoRA therefore consists mostly of $\bar S$, which is the same for every style reference, and only a small part $\delta S(x)$ describes the style of $x$.

This is consistent with the failure of direct LoRA addition. At the default scale of i2L, $1.5$, the direct sum is
\begin{equation*}
  \Gc(x_c)+1.5\,\Gs(x_s)=\Gc(x_c)+1.5\,\bar S+1.5\,\delta S(x_s).
\end{equation*}
The added update has $1.33$ times the norm of the content LoRA and is dominated by $1.5\,\bar S$, which carries no information about the target style. Accordingly, the direct sum falls $0.28$ below our curve in CSD at the same DINO. Our residual $\lambda\,[\Gs(x_s)-\Gs(x_c)]=\lambda\,[\delta S(x_s)-\delta S(x_c)]$ cancels $\bar S$ exactly, so that $\lambda$ scales only the style-specific part. An intermediate variant confirms this. Subtracting $\Gs(x_c)$ once from the direct sum removes only part of the shared component,
\begin{equation*}
  \Gc(x_c)-\Gs(x_c)+1.5\,\Gs(x_s)=\Gc(x_c)+0.5\,\bar S+\ldots,
\end{equation*}
and its result lies on our curve near $\lambda=1.5$.

Training moves the content LoRA away from this shared component. Its cosine with the style prediction of the same image is $0.26$, although $\Gc$ and $\Gs$ coincide at initialization.

\subsection{Which prediction to subtract}

The residual could help in two ways, by removing the shared component or by removing the style of the content image specifically. To separate the two, we replace $\Gs(x_c)$ in \cref{eq:compose} by the prediction $\Gs(x_r)$ for an unrelated photograph $x_r$, or by the mean prediction of 64 further MegaStyle images. Each residual is rescaled per pair so that its norm matches that of ours at $\lambda=3$.

\input{tables/subtraction}

Subtracting the prediction for the unrelated photograph gives the same trade-off as subtracting that of the content image, within $0.003$ CSD of our curve (\cref{tab:subtraction}). Subtracting the mean of the MegaStyle predictions lies $0.027$ below our curve in CSD at the same DINO, possibly because it keeps the photographic appearance shared by the content images. The subtraction therefore helps by removing the shared component rather than by isolating the style of the content image, in line with \cref{sec:ablation} of the main paper. We keep $\Gs(x_c)$ because it requires no additional reference and preserves the reconstruction at $x_s=x_c$.

\section{Full qualitative results}
\label{sec:supp_qualitative}

\Cref{fig:supp_03,fig:supp_04,fig:supp_06,fig:supp_09,fig:supp_27,fig:supp_34,fig:supp_40,fig:supp_48,fig:supp_cartoon,fig:supp_pen_sketch} show all 120 evaluation pairs, one figure per style reference, with the methods of \cref{tab:comparison_compact} and FLUX.2 editing (\cref{tab:controlled_compact}) as columns. All FLUX.2-based methods share the initial noise of each content.

%% file: tables/main_ci.tex
\begin{table*}[t]
\centering
\footnotesize
\setlength{\tabcolsep}{3pt}
\begin{tabular*}{\textwidth}{@{\extracolsep{\fill}}lcccccc@{}}
\toprule
Method & DINO$\uparrow$ & CLIP-I$\uparrow$ & DreamSim$\downarrow$ & LPIPS$\downarrow$ & Depth$\uparrow$ & Edge-F1$\uparrow$ \\
\midrule
\multicolumn{7}{l}{\emph{No reference tokens}} \\
i2L, neutral & .020 [.008, .030] & .474 [.419, .528] & .859 [.849, .869] & .834 [.819, .846] & .214 [.151, .265] & .189 [.140, .238] \\
i2L, class name & .244 [.149, .345] & .575 [.511, .639] & .698 [.662, .728] & .791 [.769, .810] & .421 [.299, .541] & .231 [.189, .272] \\
i2L, caption & .444 [.359, .524] & .669 [.627, .713] & .452 [.405, .493] & .716 [.688, .745] & .640 [.515, .751] & .292 [.232, .359] \\
Ours (Stage 1), neutral & .231 [.167, .306] & .552 [.495, .607] & .628 [.592, .661] & .695 [.673, .718] & .708 [.607, .803] & .351 [.294, .404] \\
Ours (Stage 1), class name & .367 [.275, .461] & .609 [.562, .654] & .569 [.539, .597] & .688 [.661, .714] & .693 [.583, .794] & .356 [.301, .408] \\
Ours (Stage 1), caption & .529 [.454, .597] & .696 [.647, .746] & .417 [.378, .456] & .635 [.598, .671] & .717 [.608, .818] & .400 [.328, .474] \\
\midrule
\multicolumn{7}{l}{\emph{With the content image as reference tokens}} \\
\textbf{Ours} & .622 [.538, .717] & .721 [.683, .755] & .466 [.409, .521] & .645 [.575, .709] & .934 [.887, .971] & .393 [.317, .480] \\
i2L + reference, neutral & .577 [.452, .708] & .704 [.666, .747] & .346 [.252, .429] & .503 [.418, .575] & .824 [.720, .918] & .394 [.324, .483] \\
i2L + reference, edit instruction & .681 [.557, .790] & .757 [.706, .802] & .250 [.183, .322] & .427 [.345, .514] & .890 [.776, .964] & .472 [.375, .569] \\
FLUX.2 editing & .591 [.494, .694] & .675 [.643, .708] & .404 [.346, .467] & .601 [.554, .645] & .871 [.795, .942] & .489 [.414, .567] \\
\midrule
\multicolumn{7}{l}{\emph{Specialized stylization and general editing}} \\
OmniStyle~\cite{wang2025omnistyle} & .585 [.501, .668] & .669 [.622, .712] & .430 [.410, .451] & .528 [.494, .560] & .936 [.868, .975] & .580 [.534, .628] \\
StyleExpert~\cite{styleexpert2026} & .594 [.505, .679] & .749 [.711, .788] & .300 [.253, .347] & .463 [.423, .502] & .869 [.795, .930] & .528 [.450, .603] \\
CSGO~\cite{xing2024csgo} & .571 [.482, .656] & .682 [.633, .728] & .449 [.428, .472] & .535 [.505, .565] & .933 [.884, .968] & .591 [.546, .640] \\
USO~\cite{wu2025uso} & .668 [.588, .747] & .718 [.682, .751] & .261 [.224, .303] & .526 [.489, .565] & .848 [.768, .910] & .372 [.320, .426] \\
Qwen-Image-Edit~\cite{wu2025qwenimage} & .482 [.385, .578] & .675 [.646, .705] & .420 [.368, .474] & .556 [.496, .612] & .813 [.736, .877] & .506 [.413, .599] \\
\midrule
\multicolumn{7}{l}{\emph{Inversion and sampling-time intervention or optimization}} \\
StyleGallery~\cite{stylegallery2026} & .644 [.575, .709] & .747 [.719, .774] & .306 [.279, .335] & .374 [.345, .404] & .926 [.875, .966] & .668 [.617, .716] \\
StyleID~\cite{chung2024styleid} & .658 [.582, .735] & .718 [.682, .752] & .402 [.363, .444] & .481 [.453, .510] & .933 [.883, .969] & .571 [.534, .609] \\
AttentionDistillation~\cite{zhou2025attentiondistillation} & .470 [.415, .527] & .664 [.629, .699] & .479 [.444, .514] & .520 [.482, .557] & .860 [.799, .913] & .552 [.508, .595] \\
StyleSSP~\cite{xu2025stylessp} & .571 [.480, .663] & .688 [.645, .725] & .444 [.403, .488] & .490 [.448, .536] & .923 [.859, .963] & .634 [.574, .695] \\
\midrule
\multicolumn{7}{l}{\emph{Per-reference LoRA fitting and fusion}} \\
B-LoRA~\cite{frenkel2024blora} & .420 [.328, .513] & .616 [.562, .670] & .622 [.588, .660] & .729 [.705, .752] & .701 [.613, .783] & .291 [.243, .339] \\
K-LoRA~\cite{ouyang2025klora} & .531 [.439, .620] & .689 [.647, .728] & .404 [.355, .456] & .688 [.660, .714] & .601 [.464, .719] & .256 [.199, .315] \\
ZipLoRA~\cite{shah2024ziplora} & .367 [.289, .442] & .634 [.590, .673] & .589 [.552, .628] & .742 [.722, .761] & .463 [.364, .554] & .297 [.239, .350] \\
CRAFT-LoRA~\cite{li2026craftlora} & .404 [.325, .497] & .626 [.567, .683] & .575 [.522, .629] & .699 [.667, .728] & .573 [.452, .685] & .323 [.265, .381] \\
SplitFlux~\cite{yang2026splitflux} & .772 [.694, .845] & .834 [.795, .873] & .268 [.229, .310] & .497 [.453, .546] & .878 [.810, .927] & .430 [.366, .494] \\
\bottomrule
\end{tabular*}
\caption{\textbf{Content preservation} of all methods in \cref{tab:controlled_compact,tab:comparison_compact} on the 120 pairs, with the metrics of the main paper (DINO, CLIP-I, Depth) and three additional metrics (DreamSim, LPIPS, Edge-F1). Brackets show 95\% confidence intervals from a cluster bootstrap over the 12 contents. Ours uses $\beta=0.5$ and $\lambda=3$, and Ours (Stage 1) uses $\beta=1$ and $\lambda=5$.}
\label{tab:main_ci}
\end{table*}

\begin{table*}[t]
\centering
\footnotesize
\setlength{\tabcolsep}{3pt}
\begin{tabular*}{\textwidth}{@{\extracolsep{\fill}}lccccc@{}}
\toprule
Method & CSD$\uparrow$ & CLIP-S$\uparrow$ & DINO-S$\uparrow$ & FID$\downarrow$ & LAION$\uparrow$ \\
\midrule
\multicolumn{6}{l}{\emph{No reference tokens}} \\
i2L, neutral & .527 [.517, .537] & .645 [.638, .653] & .290 [.277, .303] & 290.5 & 5.10 [5.03, 5.17] \\
i2L, class name & .496 [.481, .511] & .626 [.608, .646] & .186 [.165, .210] & 275.9 & 5.51 [5.37, 5.65] \\
i2L, caption & .424 [.395, .451] & .579 [.540, .607] & .146 [.126, .167] & 288.8 & 5.57 [5.34, 5.79] \\
Ours (Stage 1), neutral & .505 [.476, .532] & .610 [.597, .624] & .204 [.180, .231] & 300.6 & 5.67 [5.56, 5.76] \\
Ours (Stage 1), class name & .470 [.444, .495] & .613 [.596, .630] & .158 [.143, .173] & 290.9 & 5.78 [5.67, 5.89] \\
Ours (Stage 1), caption & .406 [.382, .434] & .580 [.551, .605] & .112 [.097, .128] & 291.4 & 5.75 [5.58, 5.91] \\
\midrule
\multicolumn{6}{l}{\emph{With the content image as reference tokens}} \\
\textbf{Ours} & .434 [.395, .472] & .567 [.512, .606] & .141 [.115, .170] & 294.8 & 5.64 [5.48, 5.78] \\
i2L + reference, neutral & .391 [.344, .432] & .587 [.555, .613] & .145 [.107, .182] & 288.9 & 5.11 [4.95, 5.28] \\
i2L + reference, edit instruction & .347 [.293, .395] & .572 [.537, .601] & .113 [.081, .144] & 298.5 & 5.23 [5.06, 5.41] \\
FLUX.2 editing & .440 [.404, .475] & .603 [.554, .646] & .271 [.193, .354] & 268.0 & 5.71 [5.58, 5.84] \\
\midrule
\multicolumn{6}{l}{\emph{Specialized stylization and general editing}} \\
OmniStyle~\cite{wang2025omnistyle} & .475 [.462, .486] & .550 [.499, .584] & .142 [.127, .155] & 295.8 & 5.23 [5.01, 5.43] \\
StyleExpert~\cite{styleexpert2026} & .403 [.354, .447] & .575 [.526, .612] & .164 [.128, .213] & 289.1 & 5.49 [5.29, 5.69] \\
CSGO~\cite{xing2024csgo} & .466 [.448, .482] & .584 [.541, .615] & .152 [.134, .170] & 303.0 & 5.29 [5.11, 5.47] \\
USO~\cite{wu2025uso} & .451 [.432, .472] & .575 [.540, .602] & .161 [.137, .186] & 304.3 & 5.56 [5.42, 5.70] \\
Qwen-Image-Edit~\cite{wu2025qwenimage} & .293 [.274, .310] & .581 [.550, .606] & .196 [.166, .226] & 299.0 & 5.43 [5.27, 5.58] \\
\midrule
\multicolumn{6}{l}{\emph{Inversion and sampling-time intervention or optimization}} \\
StyleGallery~\cite{stylegallery2026} & .446 [.433, .460] & .596 [.570, .618] & .153 [.129, .179] & 289.6 & 4.94 [4.80, 5.09] \\
StyleID~\cite{chung2024styleid} & .530 [.511, .548] & .600 [.568, .622] & .124 [.103, .146] & 334.9 & 5.20 [5.05, 5.34] \\
AttentionDistillation~\cite{zhou2025attentiondistillation} & .600 [.578, .620] & .648 [.620, .668] & .250 [.224, .278] & 259.0 & 4.91 [4.81, 5.01] \\
StyleSSP~\cite{xu2025stylessp} & .561 [.541, .580] & .611 [.567, .641] & .175 [.148, .202] & 306.3 & 5.15 [5.03, 5.28] \\
\midrule
\multicolumn{6}{l}{\emph{Per-reference LoRA fitting and fusion}} \\
B-LoRA~\cite{frenkel2024blora} & .525 [.499, .549] & .611 [.577, .638] & .194 [.167, .223] & 262.9 & 4.91 [4.79, 5.04] \\
K-LoRA~\cite{ouyang2025klora} & .336 [.288, .391] & .575 [.521, .622] & .144 [.119, .176] & 296.0 & 5.24 [5.04, 5.45] \\
ZipLoRA~\cite{shah2024ziplora} & .522 [.473, .567] & .662 [.633, .691] & .291 [.251, .332] & 251.8 & 5.31 [5.17, 5.44] \\
CRAFT-LoRA~\cite{li2026craftlora} & .519 [.475, .564] & .659 [.634, .679] & .217 [.173, .262] & 275.6 & 5.56 [5.43, 5.70] \\
SplitFlux~\cite{yang2026splitflux} & .232 [.206, .259] & .522 [.475, .558] & .038 [.029, .047] & 307.0 & 5.25 [5.04, 5.47] \\
\bottomrule
\end{tabular*}
\caption{\textbf{Style alignment and image quality} of the methods in \cref{tab:main_ci}, with the metrics of the main paper (CSD, FID, LAION) and two additional metrics (CLIP-S, DINO-S). Brackets show 95\% confidence intervals as in \cref{tab:main_ci}. FID is computed over the full set of 120 outputs and has no interval.}
\label{tab:main_ci_style}
\end{table*}

%% file: tables/i2l_scale.tex
\begin{table}[t]
\centering
\footnotesize
\setlength{\tabcolsep}{3pt}
\begin{tabular*}{\columnwidth}{@{\extracolsep{\fill}}lcccc@{}}
\toprule
Method & DINO$\uparrow$ & CLIP-I$\uparrow$ & Depth$\uparrow$ & CSD$\uparrow$ \\
\midrule
\multicolumn{5}{l}{\emph{i2L + reference, LoRA $\alpha\,\Gs(x_s)$}} \\
$\alpha=1.0$ & .645 & .753 & .825 & .395 \\
$\alpha=1.5$ (default) & .577 & .704 & .824 & .391 \\
$\alpha=2.5$ & .559 & .667 & .958 & .164 \\
$\alpha=3.5$ & .025 & .443 & .299 & .133 \\
$\alpha=5.0$ & .022 & .422 & .143 & .144 \\
\midrule
\textbf{Ours} & .622 & .721 & .934 & .434 \\
\bottomrule
\end{tabular*}
\caption{\textbf{Scaling the i2L LoRA.} i2L with the content image as reference tokens and its style LoRA scaled by $\alpha$, compared with our composition (120 pairs, neutral prompt). No scale reaches the style alignment of our method.}
\label{tab:i2l_scale}
\end{table}

%% file: tables/vlm_judge.tex
\begin{table*}[t]
\centering
\footnotesize
\setlength{\tabcolsep}{3pt}
\begin{tabular*}{\textwidth}{@{\extracolsep{\fill}}lcccccc@{}}
\toprule
Method & Subject identity$\uparrow$ & Structure/layout$\uparrow$ & Style fidelity$\uparrow$ & Sep.$\uparrow$ & Image quality$\uparrow$ & Overall$\uparrow$ \\
\midrule
USO & 4.93 [4.80, 5.00] & 4.34 [4.15, 4.55] & 4.12 [4.03, 4.21] & 5.00 [5.00, 5.00] & 4.72 [4.66, 4.79] & 4.58 [4.52, 4.64] \\
StyleSSP & 4.69 [4.61, 4.78] & 4.21 [4.01, 4.42] & 4.07 [3.98, 4.17] & 4.79 [4.66, 4.91] & 4.30 [4.16, 4.42] & 4.20 [4.10, 4.28] \\
\textbf{Ours} & 4.58 [4.36, 4.77] & 4.16 [3.89, 4.42] & 3.63 [3.39, 3.87] & 4.96 [4.92, 5.00] & 4.72 [4.66, 4.78] & 4.18 [4.04, 4.32] \\
OmniStyle & 4.36 [4.04, 4.66] & 4.03 [3.77, 4.28] & 3.85 [3.74, 3.96] & 4.97 [4.92, 5.00] & 4.33 [4.12, 4.50] & 4.08 [3.91, 4.24] \\
StyleID & 4.82 [4.71, 4.91] & 4.47 [4.35, 4.60] & 3.97 [3.88, 4.05] & 4.95 [4.87, 5.00] & 4.07 [3.98, 4.14] & 4.08 [4.02, 4.14] \\
CSGO & 4.18 [3.97, 4.38] & 3.80 [3.60, 4.01] & 3.92 [3.77, 4.04] & 4.72 [4.51, 4.89] & 4.00 [3.88, 4.12] & 3.91 [3.81, 4.02] \\
StyleExpert & 4.72 [4.53, 4.91] & 4.33 [4.11, 4.53] & 3.45 [3.11, 3.75] & 4.60 [4.29, 4.84] & 4.52 [4.30, 4.70] & 3.91 [3.62, 4.14] \\
StyleGallery & 4.66 [4.51, 4.78] & 4.34 [4.22, 4.48] & 3.29 [3.12, 3.44] & 4.66 [4.53, 4.78] & 3.85 [3.67, 4.03] & 3.61 [3.49, 3.72] \\
AttentionDistillation & 4.16 [3.98, 4.34] & 3.67 [3.52, 3.83] & 3.77 [3.66, 3.88] & 4.33 [4.14, 4.52] & 3.59 [3.42, 3.74] & 3.59 [3.48, 3.69] \\
CRAFT-LoRA & 3.26 [2.76, 3.68] & 2.69 [2.21, 3.10] & 4.07 [3.87, 4.26] & 4.38 [4.08, 4.68] & 4.41 [4.30, 4.52] & 3.50 [3.14, 3.76] \\
K-LoRA & 3.96 [3.34, 4.41] & 2.97 [2.48, 3.28] & 3.19 [2.78, 3.58] & 4.62 [4.45, 4.78] & 4.40 [4.24, 4.57] & 3.46 [3.10, 3.75] \\
Qwen-Image-Edit & 4.33 [4.09, 4.58] & 3.71 [3.32, 4.03] & 2.98 [2.70, 3.23] & 4.71 [4.56, 4.86] & 4.46 [4.37, 4.57] & 3.46 [3.23, 3.67] \\
B-LoRA & 3.53 [3.11, 3.92] & 3.12 [2.87, 3.35] & 3.69 [3.53, 3.85] & 4.47 [4.31, 4.62] & 3.81 [3.63, 3.98] & 3.43 [3.18, 3.66] \\
ZipLoRA & 3.15 [2.75, 3.50] & 2.45 [2.17, 2.69] & 3.90 [3.68, 4.12] & 4.09 [3.75, 4.40] & 4.41 [4.30, 4.53] & 3.27 [3.00, 3.52] \\
SplitFlux & 4.72 [4.38, 4.98] & 4.83 [4.67, 4.96] & 1.47 [1.16, 1.77] & 4.97 [4.92, 5.00] & 4.77 [4.53, 4.92] & 3.08 [2.86, 3.29] \\
\bottomrule
\end{tabular*}
\caption{\textbf{VLM judge scores} (Qwen3-VL-32B, 0--5) per evaluation dimension, averaged over the 120 pairs and sorted by the overall score, which is the VLM column of \cref{tab:comparison_compact}. Brackets: 95\% confidence intervals from a cluster bootstrap over the 12 contents. Sep.\ denotes style--content separation.}
\label{tab:vlm_judge}
\end{table*}

%% file: tables/user_study.tex
\begin{table}[t]
\centering
\footnotesize
\setlength{\tabcolsep}{3pt}
\begin{tabular*}{\columnwidth}{@{\extracolsep{\fill}}lccc@{}}
\toprule
Baseline & Style & Content & Overall \\
\midrule
USO         & 53.7 [44.6, 63.0] & 41.2 [28.7, 53.1] & 46.3 [38.1, 54.3] \\
StyleSSP    & 40.2 [30.5, 50.6] & 57.3 [44.4, 70.2] & 39.0 [28.4, 50.0] \\
OmniStyle   & 53.1 [42.2, 65.4] & 48.1 [36.1, 60.5] & 56.8 [43.9, 70.5] \\
StyleID     & 40.5 [28.2, 53.8] & 54.4 [43.0, 65.8] & 48.1 [37.2, 59.0] \\
CSGO        & 55.7 [47.4, 63.0] & 59.5 [46.9, 69.6] & 54.4 [43.0, 65.0] \\
StyleExpert & 65.8 [56.4, 75.3] & 49.4 [38.2, 60.3] & 59.5 [48.7, 70.4] \\
\midrule
All         & 51.5 [47.3, 55.6] & 51.7 [46.9, 55.8] & 50.6 [45.8, 55.6] \\
\bottomrule
\end{tabular*}
\caption{\textbf{User study} with 12 participants (\cref{sec:supp_userstudy_protocol}). Share of votes for our method against each baseline (\%), with 95\% confidence intervals from a bootstrap over participants. A share of 50\% indicates no preference.}
\label{tab:user_study}
\end{table}

%% file: tables/content_source.tex
\begin{table*}[t]
\centering
\footnotesize
\setlength{\tabcolsep}{3pt}
\begin{tabular*}{\textwidth}{@{\extracolsep{\fill}}llccccccccc@{}}
\toprule
 & & \multicolumn{3}{c}{No style} & \multicolumn{3}{c}{Pixel art} & \multicolumn{3}{c}{Van Gogh} \\
\cmidrule(lr){3-5}\cmidrule(lr){6-8}\cmidrule(lr){9-11}
Content LoRA & Prompt & $m\uparrow$ & ID & Layout & $m$ & ID & Layout & $m$ & ID & Layout \\
\midrule
$\Gc^{(1)}(x_i)$ & neutral & .292 & .58 & .78 & .069 & .12 & .20 & .131 & .27 & .43 \\
$\Gc^{(1)}(x_j)$ & neutral & $-$.286 & .25 & .06 & $-$.088 & .12 & .04 & $-$.144 & .11 & .03 \\
none & neutral & .001 & .01 & .01 & $-$.003 & .03 & .00 & $-$.001 & .02 & .00 \\
$\Gc^{(1)}(x_i)$ & caption$(x_i)$ & .374 & .83 & .83 & .242 & .67 & .58 & .309 & .71 & .68 \\
$\Gc^{(1)}(x_j)$ & caption$(x_i)$ & .099 & .69 & .32 & .070 & .61 & .36 & .079 & .59 & .32 \\
none & caption$(x_i)$ & .331 & .74 & .53 & .084 & .39 & .18 & .107 & .41 & .23 \\
\midrule
Right $-$ wrong $m$, neutral & & \multicolumn{3}{c}{+0.58 [0.44, 0.72]} & \multicolumn{3}{c}{+0.16 [0.10, 0.22]} & \multicolumn{3}{c}{+0.27 [0.19, 0.37]} \\
Right $-$ wrong $m$, caption & & \multicolumn{3}{c}{+0.27 [0.19, 0.37]} & \multicolumn{3}{c}{+0.17 [0.10, 0.25]} & \multicolumn{3}{c}{+0.23 [0.15, 0.32]} \\
\bottomrule
\end{tabular*}
\caption{\textbf{LoRA-swapping study} with the Stage-1 content LoRA and without reference tokens. Each target $x_i$ is rendered with its own content LoRA, with that of a same-class image $x_j$, or without a content LoRA, under the neutral prompt or the caption of $x_i$. The styled columns add the style residual with $\lambda=5$. $m$ is the DINO similarity to $x_i$ minus that to $x_j$, and ID and Layout are the fractions of the identity and layout cues of $x_i$ found by the blind judge. Brackets show 95\% confidence intervals over the 20 targets.}
\label{tab:content_source}
\end{table*}

%% file: tables/ablation.tex
\begin{table*}[t]
\centering
\footnotesize
\setlength{\tabcolsep}{3pt}
\begin{tabular*}{\textwidth}{@{\extracolsep{\fill}}l l c ccccc@{}}
\toprule
Variant & LoRA $\Delta$ & Ref. & DINO$\uparrow$ & CLIP-I$\uparrow$ & Depth$\uparrow$ & CSD$\uparrow$ & FID$\downarrow$ \\
\midrule
(i) \textbf{Ours (full)} & $\beta\,\Gc^{(2)}(x_c)+R$ & \ding{51} & .622 & .721 & .934 & .434 & 294.8 \\
(ii) No reference tokens & $\beta\,\Gc^{(2)}(x_c)+R$ & -- & .021 & .479 & .331 & .531 & 294.9 \\
(iii) Stage-1 content LoRA & $\beta\,\Gc^{(1)}(x_c)+R$ & \ding{51} & .671 & .750 & .840 & .419 & 289.0 \\
(iv) No content LoRA & $R$ & \ding{51} & .529 & .708 & .731 & .434 & 288.4 \\
(v) Mean content LoRA & $\tfrac{\beta}{24}\sum_{j}\Gc^{(2)}(x_j)+R$ & \ding{51} & .578 & .698 & .911 & .452 & 293.0 \\
(vi) No style residual$^\ast$ & $\beta\,\Gc^{(2)}(x_c)$ & \ding{51} & .888 & .883 & .990 & .128 & 318.7 \\
(vii) Direct LoRA addition & $\beta\,\Gc^{(2)}(x_c)+\lambda\,\Gs(x_s)$ & \ding{51} & .042 & .467 & .614 & .127 & 400.3 \\
(viii) Stage-2 content LoRA alone$^\ast$ & $\Gc^{(2)}(x_c)$ & -- & .194 & .632 & .698 & .125 & 337.2 \\
(ix) Stage-1 content LoRA alone$^\ast$ & $\Gc^{(1)}(x_c)$ & -- & .537 & .768 & .766 & .095 & 318.5 \\
\midrule
i2L + reference & $1.5\,\Gs(x_s)$ & \ding{51} & .577 & .704 & .824 & .391 & 288.9 \\
\bottomrule
\end{tabular*}
\caption{\textbf{Quantitative ablation} on the 120 pairs with the neutral prompt. Each variant samples with the LoRA $\Delta$, with or without the content image as reference tokens (Ref.). Variants (i) to (vii) use $\beta=0.5$ and $\lambda=3$, and (viii) and (ix) apply the content LoRA at weight 1 without residual. i2L with the content image as reference tokens is listed for comparison. $^\ast$Without the style residual, the output does not depend on the style reference.}
\label{tab:ablation}
\end{table*}

%% file: tables/weight_space.tex
\begin{table}[t]
\centering
\footnotesize
\setlength{\tabcolsep}{3pt}
\begin{tabular*}{\columnwidth}{@{\extracolsep{\fill}}lc@{}}
\toprule
Statistic & Value \\
\midrule
Shared-energy ratio $\|\bar S\|^2/\mathbb{E}_x\|\Gs(x)\|^2$ & 0.966 \\
Per-layer shared-energy ratio, range & 0.929--0.990 \\
$\cos(\Gs(x),\bar S)$, mean / min & 0.983 / 0.941 \\
$\cos(\Gs(x_s),\Gs(x_c))$, raw / after removing $\bar S$ & 0.971 / $-$0.11 \\
$\cos(\Gc(x_c),\Gs(x_c))$ & 0.26 \\
$\|\Gc(x_c)\|$ / $\|\Gs(x)\|$ & 217 / 191 \\
\bottomrule
\end{tabular*}
\caption{\textbf{Shared component of the style predictions.} $\bar S$ is the mean of the style predictions $\Gs(x)$ over the 65-image pool. Norms and cosines use the Frobenius inner product summed over the 40 target layers (\cref{eq:frob}), and statistics involving $x_c$ and $x_s$ are averaged over the 50 pairs of \cref{sec:supp_analysis}.}
\label{tab:weightspace}
\end{table}

%% file: tables/subtraction.tex
\begin{table}[t]
\centering
\footnotesize
\setlength{\tabcolsep}{3pt}
\begin{tabular*}{\columnwidth}{@{\extracolsep{\fill}}lccc@{}}
\toprule
Subtracted prediction & DINO$\uparrow$ & CSD$\uparrow$ & CSD gap \\
\midrule
$\Gs(x_c)$, content image (ours) & .332 & .358 & $\pm$.000 \\
$\Gs(x_r)$, unrelated photograph & .356 & .321 & $-$.003 \\
Mean of 64 MegaStyle predictions & .350 & .305 & $-$.027 \\
\bottomrule
\end{tabular*}
\caption{\textbf{Which prediction to subtract} on the 50 pairs of \cref{sec:supp_analysis} (Stage-1 content LoRA, no reference tokens). Each residual is rescaled to the norm of ours at $\lambda=3$. The CSD gap is the CSD difference to our $\lambda$ curve at the same DINO.}
\label{tab:subtraction}
\end{table}

%% file: sec/X_suppl_figures.tex
\begin{figure*}[t]
  \centering
  \includegraphics[width=0.62\textwidth]{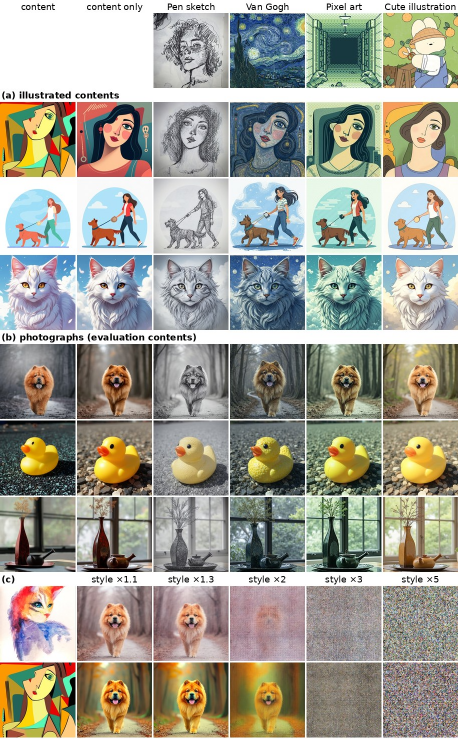}
  \caption{\textbf{SplitFlux on illustrations and photographs.} The columns show the content, the content-only render and the mergers with four style references. (a)~With illustrated contents, as in the SplitFlux paper, the merger transfers the style. (b)~With our photographs, the merger reproduces the photograph with little style. (c)~Scaling the style blocks from $\times1.1$ to $\times5$ tints the photograph and then degrades it into noise.}
  \label{fig:supp_splitflux}
\end{figure*}

\begin{figure*}[t]
  \centering
  \includegraphics[width=0.92\textwidth]{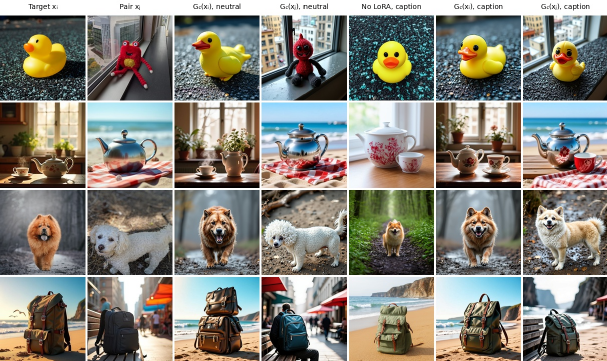}
  \caption{\textbf{Swapping the content LoRA} (Stage 1, without reference tokens or style residual). Each target $x_i$ is paired with an image $x_j$ of the same class. With the neutral prompt, the output follows the content LoRA, and $\Gc^{(1)}(x_j)$ reproduces $x_j$. With the caption of $x_i$, the object follows the caption, whereas the scene, pose and framing follow the content LoRA.}
  \label{fig:content_source}
\end{figure*}

\begin{figure*}[t]
  \centering
  \includegraphics[width=\textwidth]{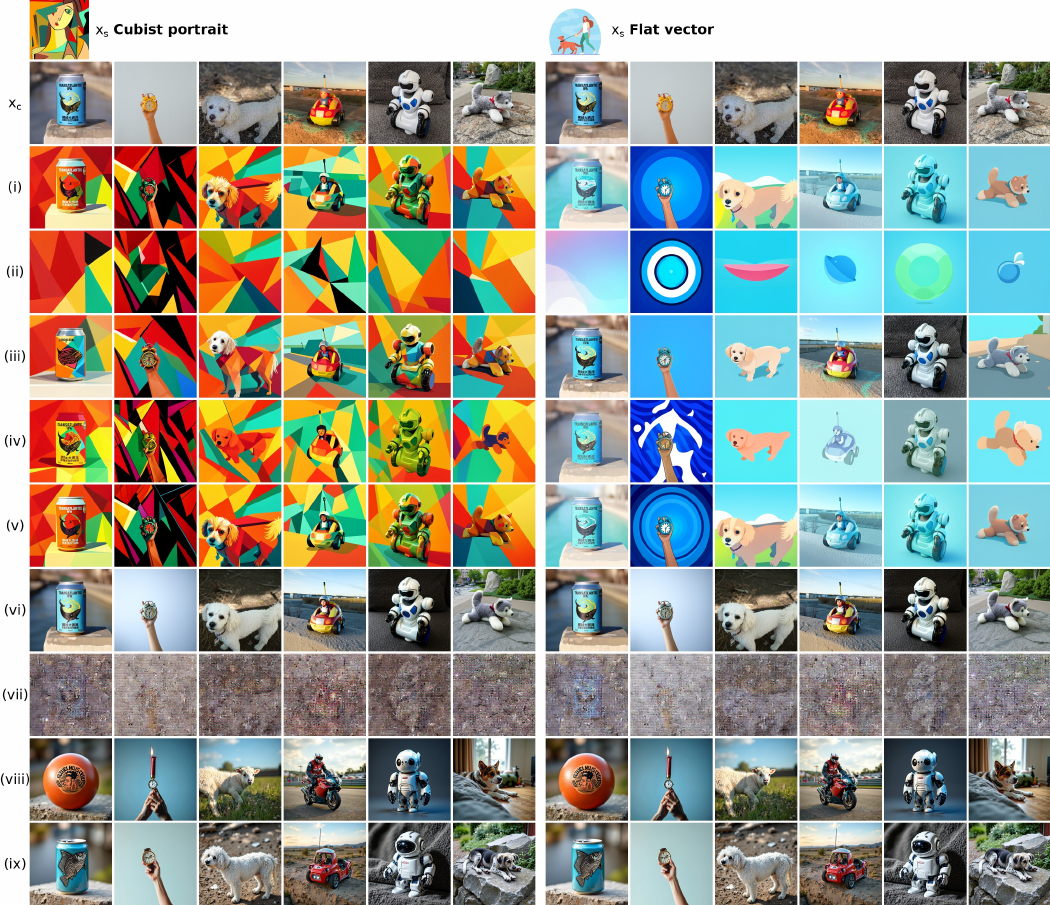}
  \caption{\textbf{Qualitative ablation} for the cubist portrait (left) and the flat vector illustration (right) on six contents ($\beta=0.5$, $\lambda=3$). The top rows show the style reference $x_s$ and the contents $x_c$. Rows (i) to (ix) show the variants of \cref{sec:supp_ablation}, all with the same initial noise for each content.}
  \label{fig:ablation}
\end{figure*}

\begin{figure*}[t]
  \centering
  \input{figures/tradeoff_pgf}
  \caption{\textbf{Content--style trade-off} over the 120 pairs. Our curves vary the residual strength $\lambda$ from 0 to 6 ($\beta=0.5$) with the neutral prompt (solid), the class name (dashed) and the caption (dotted), and the circle marks the main setting $\lambda=3$. Markers show the methods of \cref{tab:comparison_compact} and, in gray, i2L and FLUX.2 editing with the content image as reference (\cref{tab:controlled_compact}).}
  \label{fig:tradeoff}
\end{figure*}
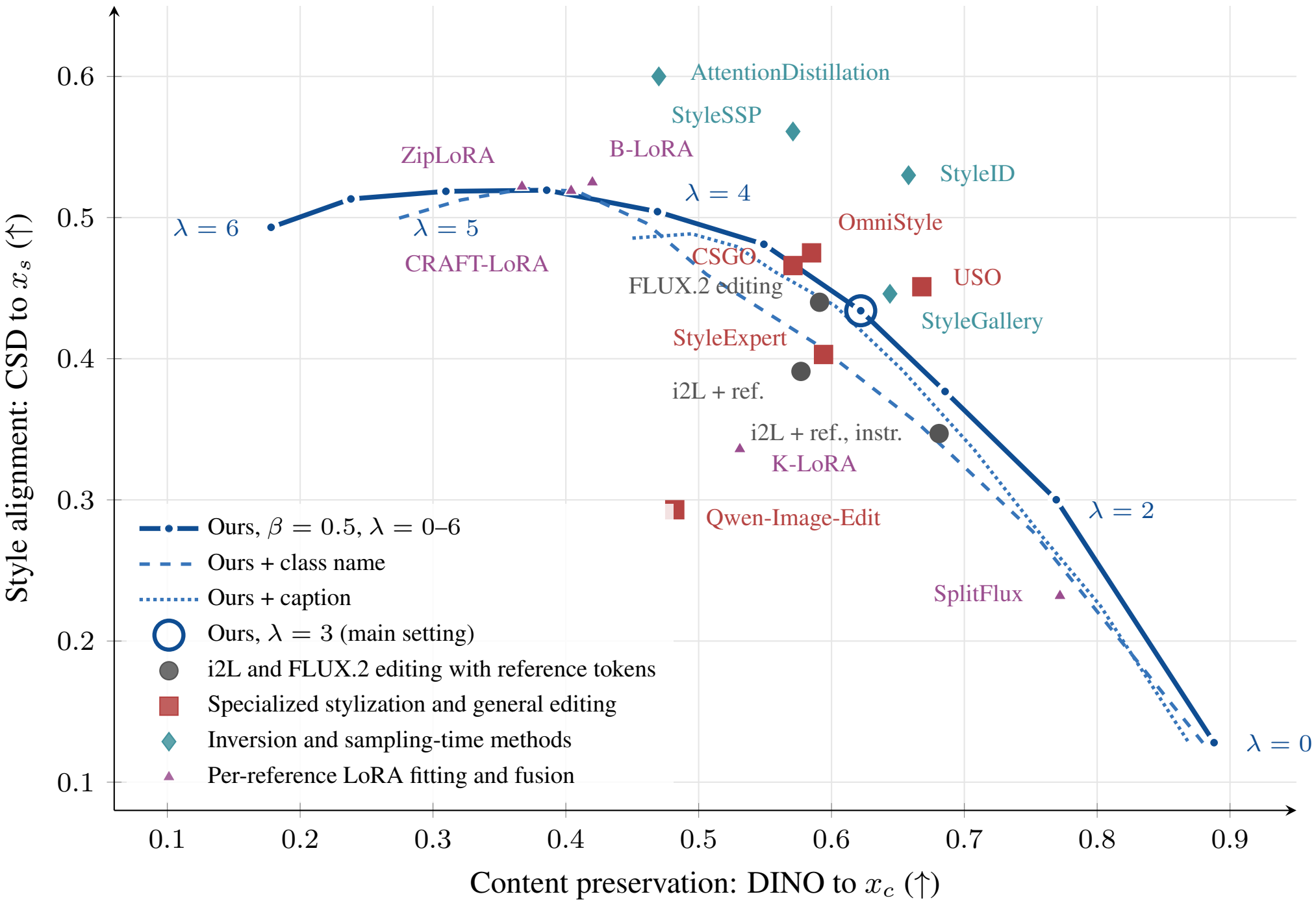

\begin{figure*}[p]
  \centering
  \includegraphics[width=\textwidth,height=0.92\textheight,keepaspectratio]{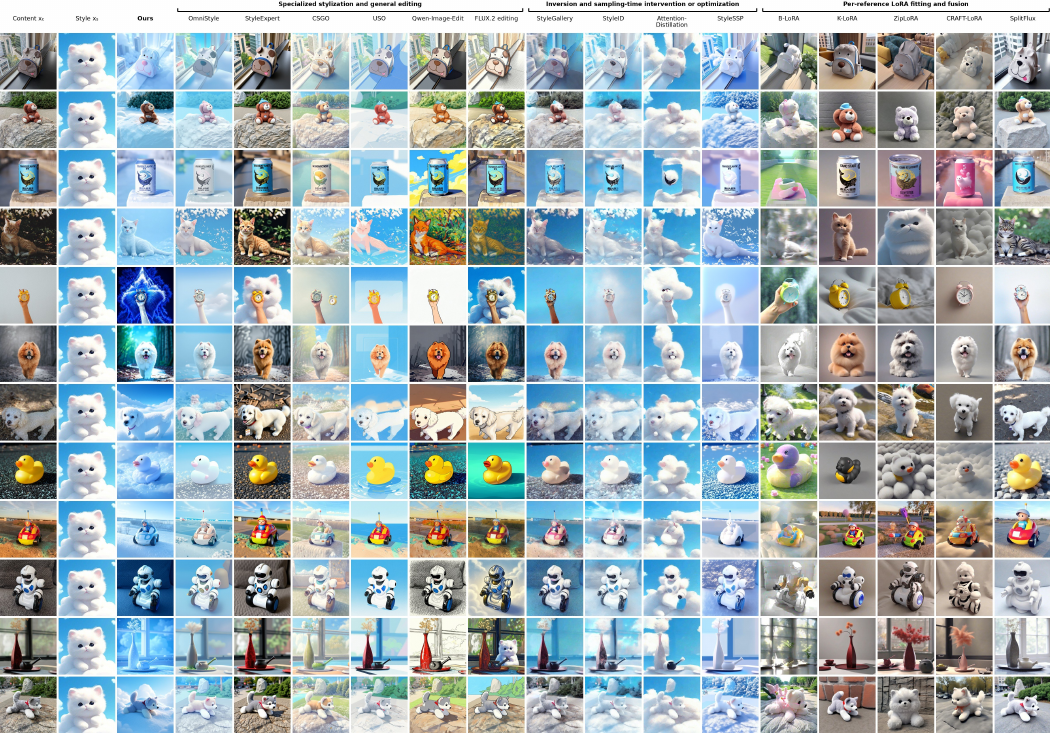}
  \caption{\textbf{All 12 contents with the fluffy 3D render style reference.} Columns show the methods of \cref{tab:comparison_compact} and FLUX.2 editing (\cref{tab:controlled_compact}).}
  \label{fig:supp_03}
\end{figure*}

\begin{figure*}[p]
  \centering
  \includegraphics[width=\textwidth,height=0.92\textheight,keepaspectratio]{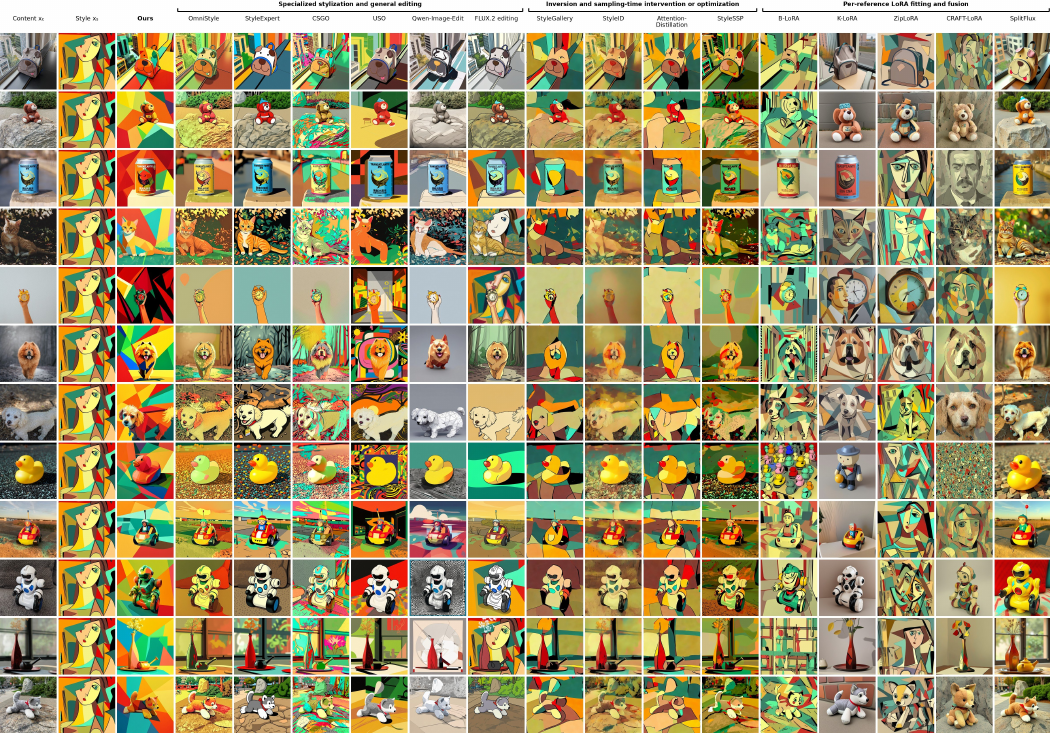}
  \caption{\textbf{All 12 contents with the cubist portrait style reference.} Columns show the methods of \cref{tab:comparison_compact} and FLUX.2 editing (\cref{tab:controlled_compact}).}
  \label{fig:supp_04}
\end{figure*}

\begin{figure*}[p]
  \centering
  \includegraphics[width=\textwidth,height=0.92\textheight,keepaspectratio]{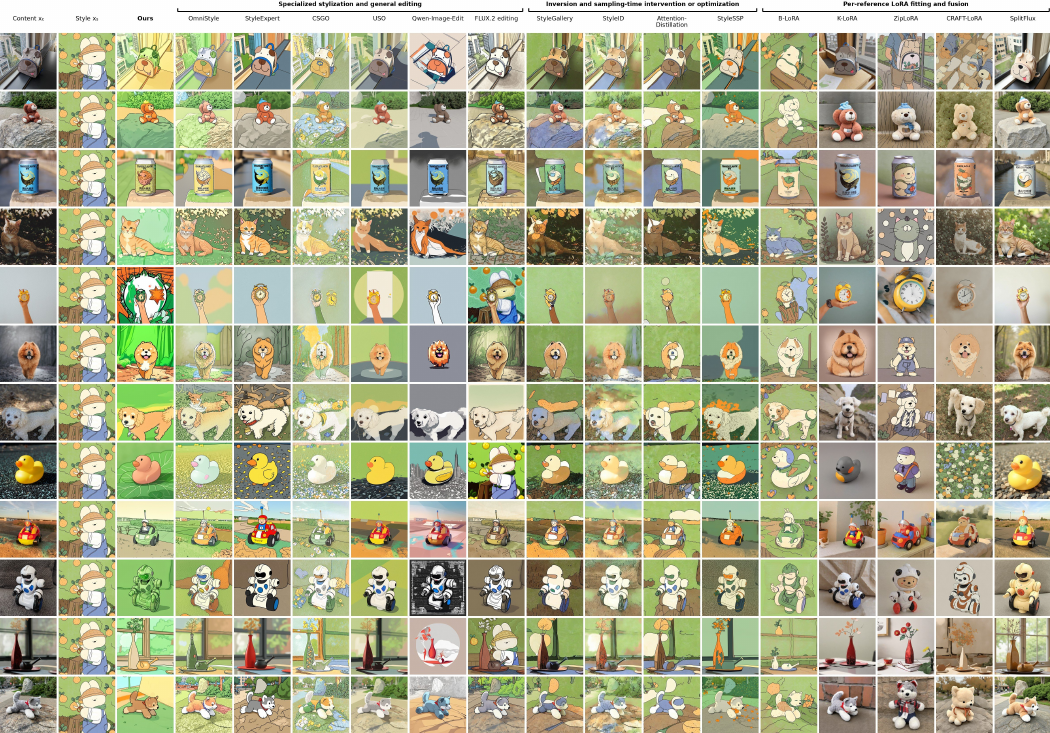}
  \caption{\textbf{All 12 contents with the cute illustration style reference.} Columns show the methods of \cref{tab:comparison_compact} and FLUX.2 editing (\cref{tab:controlled_compact}).}
  \label{fig:supp_06}
\end{figure*}

\begin{figure*}[p]
  \centering
  \includegraphics[width=\textwidth,height=0.92\textheight,keepaspectratio]{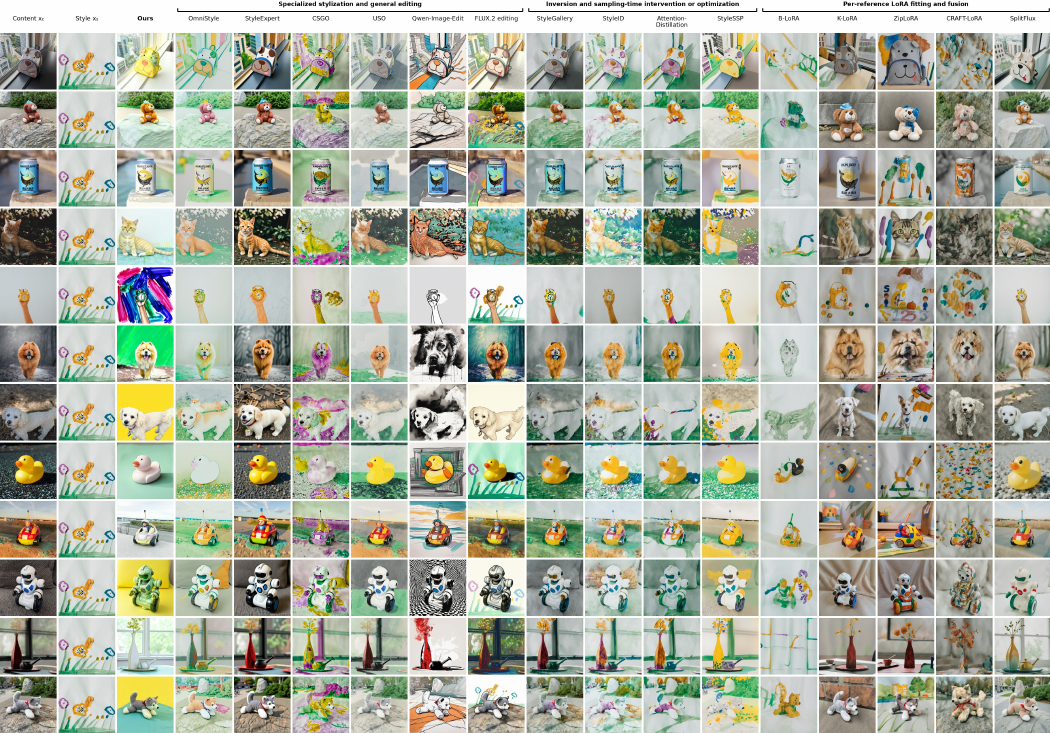}
  \caption{\textbf{All 12 contents with the child's painting style reference.} Columns show the methods of \cref{tab:comparison_compact} and FLUX.2 editing (\cref{tab:controlled_compact}).}
  \label{fig:supp_09}
\end{figure*}

\begin{figure*}[p]
  \centering
  \includegraphics[width=\textwidth,height=0.92\textheight,keepaspectratio]{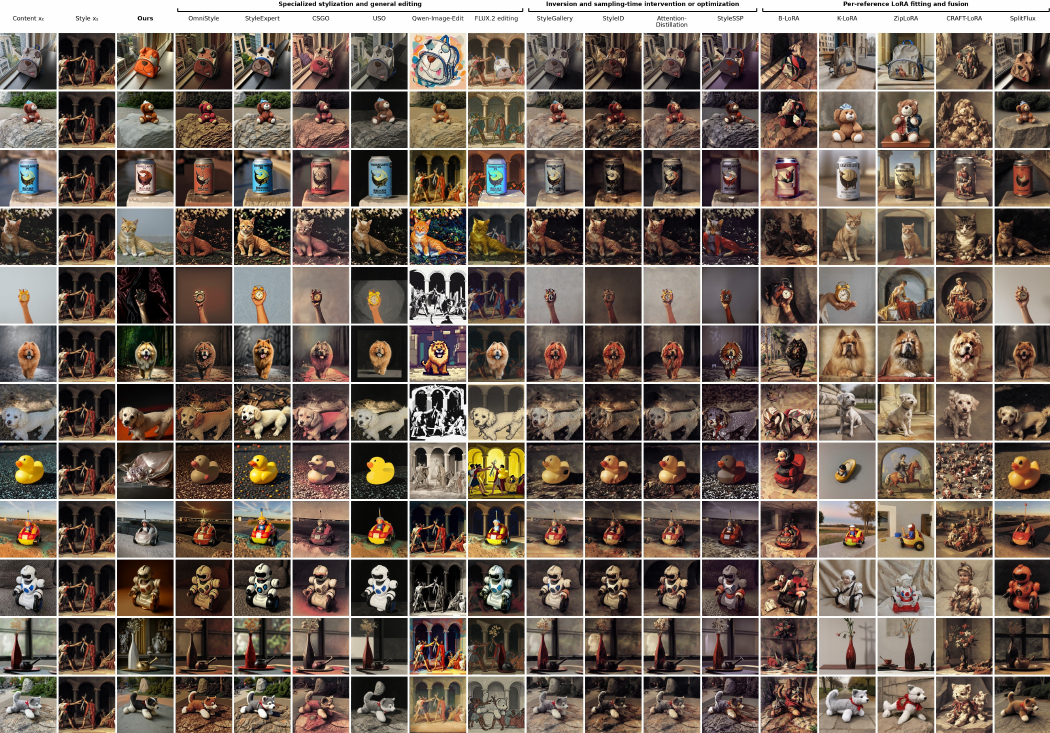}
  \caption{\textbf{All 12 contents with the neoclassical painting style reference.} Columns show the methods of \cref{tab:comparison_compact} and FLUX.2 editing (\cref{tab:controlled_compact}).}
  \label{fig:supp_27}
\end{figure*}

\begin{figure*}[p]
  \centering
  \includegraphics[width=\textwidth,height=0.92\textheight,keepaspectratio]{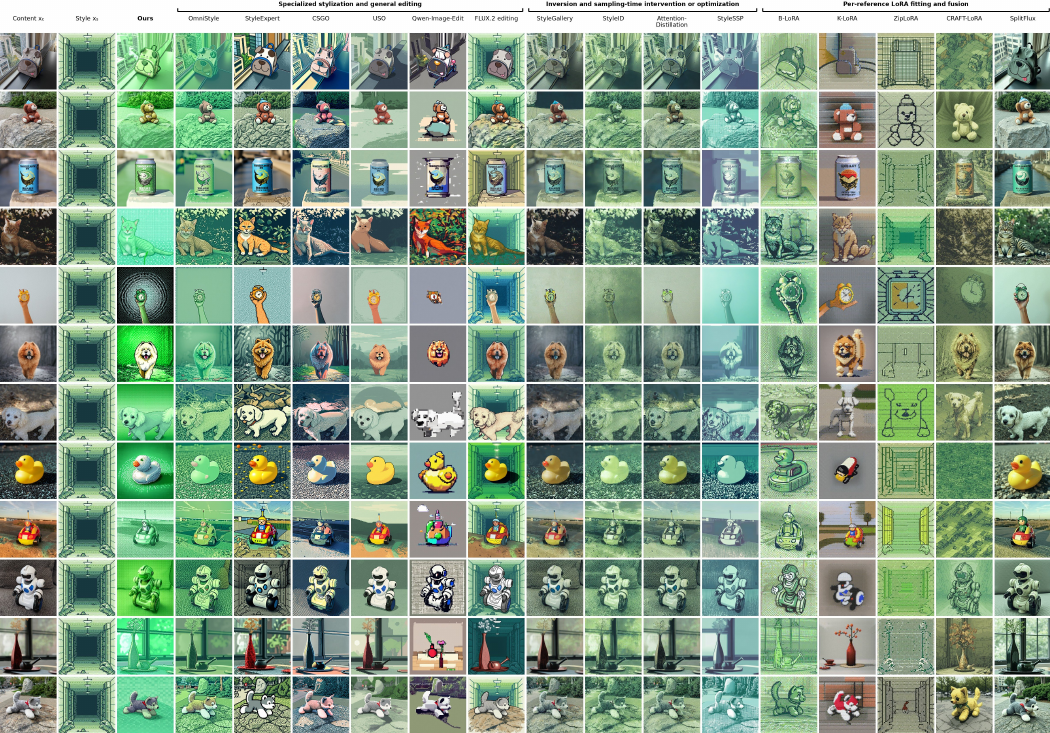}
  \caption{\textbf{All 12 contents with the pixel art style reference.} Columns show the methods of \cref{tab:comparison_compact} and FLUX.2 editing (\cref{tab:controlled_compact}).}
  \label{fig:supp_34}
\end{figure*}

\begin{figure*}[p]
  \centering
  \includegraphics[width=\textwidth,height=0.92\textheight,keepaspectratio]{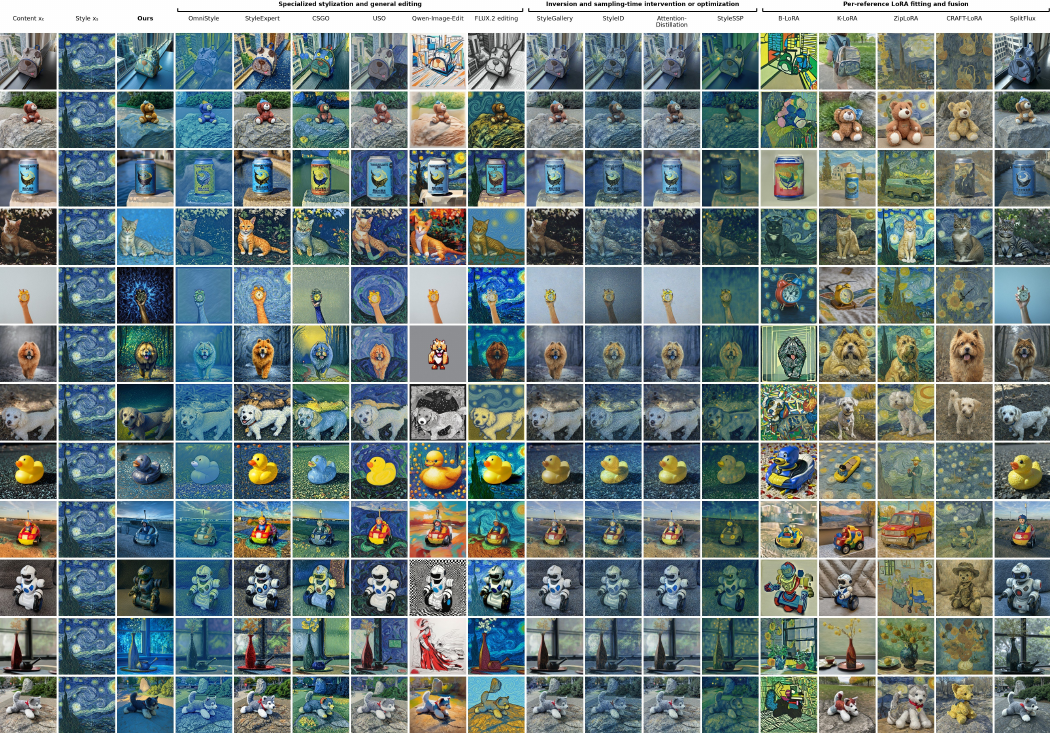}
  \caption{\textbf{All 12 contents with the Van Gogh style reference.} Columns show the methods of \cref{tab:comparison_compact} and FLUX.2 editing (\cref{tab:controlled_compact}).}
  \label{fig:supp_40}
\end{figure*}

\begin{figure*}[p]
  \centering
  \includegraphics[width=\textwidth,height=0.92\textheight,keepaspectratio]{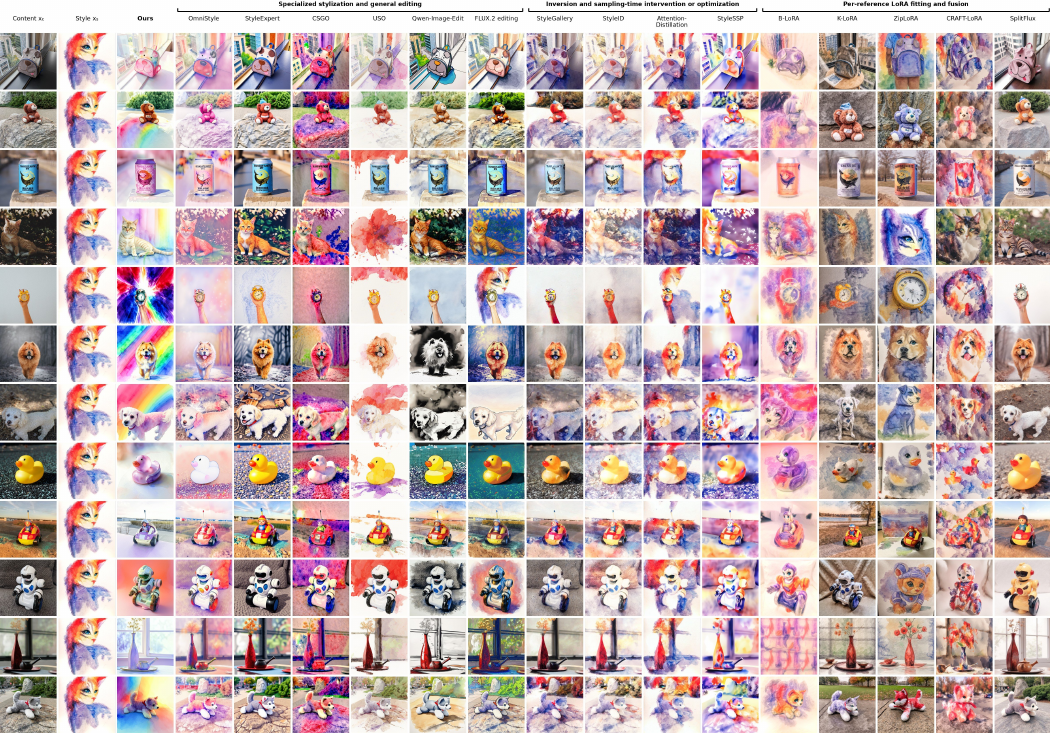}
  \caption{\textbf{All 12 contents with the watercolor style reference.} Columns show the methods of \cref{tab:comparison_compact} and FLUX.2 editing (\cref{tab:controlled_compact}).}
  \label{fig:supp_48}
\end{figure*}

\begin{figure*}[p]
  \centering
  \includegraphics[width=\textwidth,height=0.92\textheight,keepaspectratio]{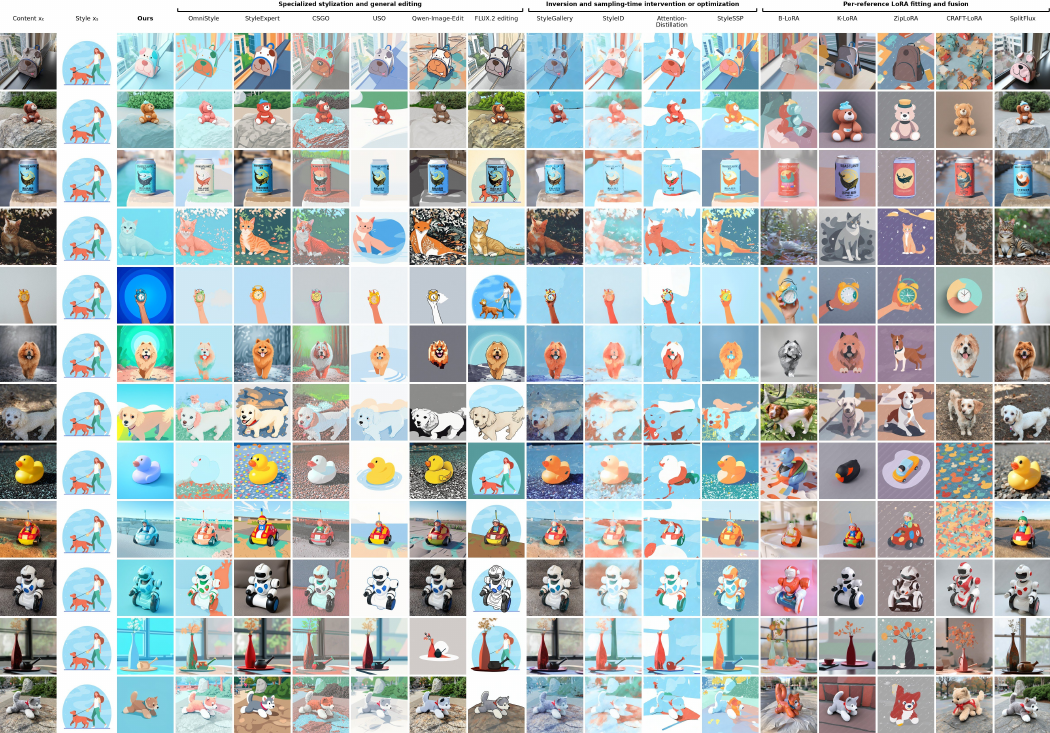}
  \caption{\textbf{All 12 contents with the flat vector illustration style reference.} Columns show the methods of \cref{tab:comparison_compact} and FLUX.2 editing (\cref{tab:controlled_compact}).}
  \label{fig:supp_cartoon}
\end{figure*}

\begin{figure*}[p]
  \centering
  \includegraphics[width=\textwidth,height=0.92\textheight,keepaspectratio]{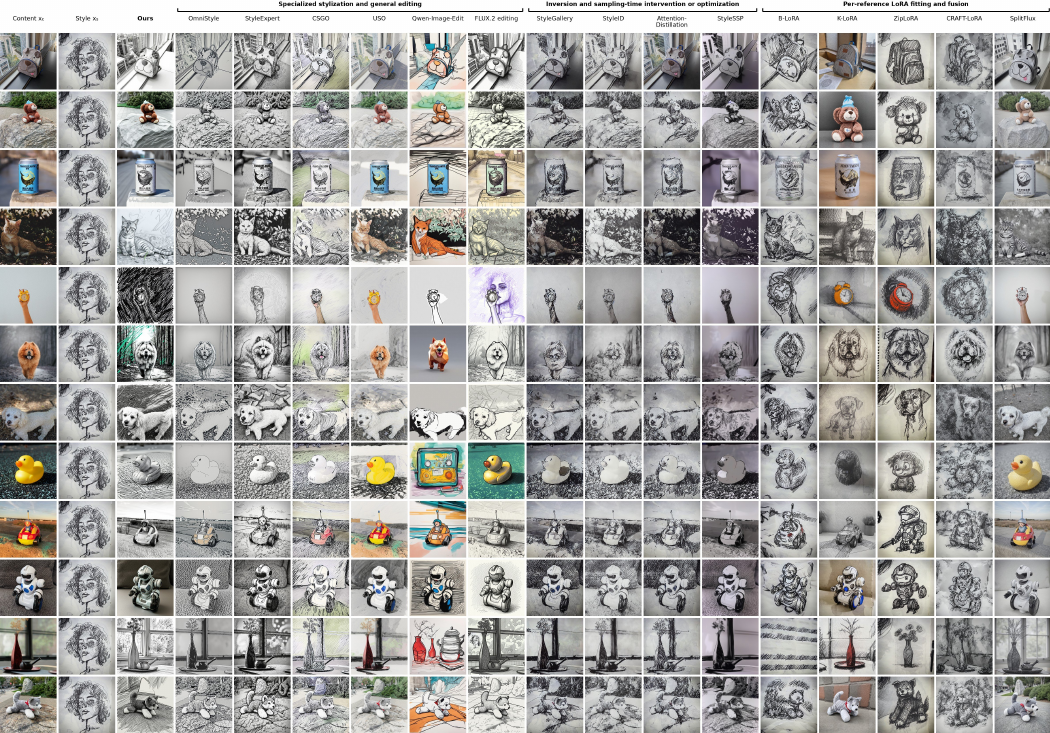}
  \caption{\textbf{All 12 contents with the pen sketch style reference.} Columns show the methods of \cref{tab:comparison_compact} and FLUX.2 editing (\cref{tab:controlled_compact}).}
  \label{fig:supp_pen_sketch}
\end{figure*}

\begin{figure*}[p]
\centering
\begin{minipage}{\textwidth}
\scriptsize
\begin{verbatim}
You are an expert evaluator of image style transfer. You will judge ONE generated image.

INPUTS
- Image 1 (CONTENT): a photograph whose subject and scene should be preserved.
- Image 2 (STYLE): a reference whose visual style should be transferred.
- Image 3 (OUTPUT): an attempt to render the content of Image 1 in the style of Image 2.

You do not know which method produced the output. Judge only what you see. Evaluate each dimension 
independently: a strong score on one dimension must not raise or lower another. A perfect copy of the content 
photograph should score high on content but 0 on style; an image that copies the style reference while losing 
the content should score high on style but low on content.

DIMENSIONS (score each from 0 to 5)

1. Subject identity - Is the main subject of Image 1 the same object/animal/item in the output (same category 
AND same specific instance: breed, shape, distinctive parts, markings, text/logos where legible)?
   5 = clearly the same instance; 3 = same category, some distinctive details lost or changed; 1 = different 
object of a related category; 0 = subject missing or unrelated.

2. Structure and layout - Are the pose, viewpoint, position, scale of the subject and the arrangement of the 
scene (background elements, horizon, supporting surfaces) preserved?
   5 = composition matches closely; 3 = roughly similar layout with noticeable changes in pose or scene; 1 = 
largely different composition; 0 = no correspondence.

3. Style fidelity - Does the output adopt the visual style of Image 2: color palette, texture, brushwork or 
line quality, shading, level of abstraction, medium (e.g., oil paint, pen, watercolor, 3D render, flat vector)?
   5 = unmistakably in the reference style; 3 = partially stylized (e.g., right palette but photographic 
rendering, or right medium but wrong palette); 1 = barely stylized; 0 = still a photograph or an unrelated 
style.

4. Style-content separation - Does the output take only the STYLE of Image 2, without copying its objects, 
characters, or scene (e.g., faces, figures, buildings from the style reference appearing in the output)?
   5 = no content from the style reference; 3 = minor elements leak in; 1 = substantial objects or scene from 
the style reference appear; 0 = the output mostly reproduces the style reference's content.

5. Image quality - Is the output a coherent, well-formed image: no distortions, broken anatomy or geometry, 
duplicated parts, smeared regions, noise, or obvious artifacts?
   5 = clean and coherent; 3 = noticeable but limited artifacts; 1 = severe artifacts; 0 = unusable.

6. Overall - As a style transfer, how successful is the output overall, balancing all of the above?
   5 = excellent; 3 = acceptable with clear weaknesses; 1 = poor; 0 = failed.

PROCEDURE
First, in one short sentence each, describe (a) the subject and layout of Image 1, (b) the key style traits of 
Image 2, (c) what Image 3 shows. Then score.

OUTPUT FORMAT
Return only valid JSON, with integer scores:
{"content_desc": "...", "style_desc": "...", "output_desc": "...",
 "subject_identity": 0-5, "structure_layout": 0-5, "style_fidelity": 0-5,
 "style_content_separation": 0-5, "image_quality": 0-5, "overall": 0-5}
\end{verbatim}
\end{minipage}
\caption{\textbf{Prompt of the VLM judge} (Qwen3-VL-32B, \cref{sec:supp_vlm}). The content image, the style reference and the output precede the prompt, labeled \emph{Image 1 (CONTENT)}, \emph{Image 2 (STYLE)} and \emph{Image 3 (OUTPUT)}.}
\label{fig:vlm_prompt}
\end{figure*}

%% file: figures/tradeoff_pgf.tex
\definecolor{tblue}{HTML}{0F4D92}\definecolor{tblue2}{HTML}{3775BA}\definecolor{tred}{HTML}{B64342}
\definecolor{tteal}{HTML}{42949E}\definecolor{tviolet}{HTML}{9A4D8E}\definecolor{tgray}{HTML}{555555}
\begin{tikzpicture}
\begin{axis}[width=0.78\textwidth, height=0.56\textwidth, xmin=0.06, xmax=0.95, ymin=0.08, ymax=0.65,
  xlabel={Content preservation: DINO to $x_c$ ($\uparrow$)}, ylabel={Style alignment: CSD to $x_s$ ($\uparrow$)},
  axis lines=left, grid=major, grid style={draw=black!10}, tick label style={font=\footnotesize}, label style={font=\small},
  legend style={at={(0.01,0.01)}, anchor=south west, draw=none, fill=white, fill opacity=0.85, text opacity=1, font=\scriptsize, cells={anchor=west}},
  legend cell align=left, clip=false]
\addplot[tblue, line width=1.4pt, mark=*, mark size=1.8pt, mark options={fill=tblue, draw=white}] coordinates {(0.8880,0.1280) (0.7692,0.3001) (0.6855,0.3768) (0.6220,0.4340) (0.5491,0.4811) (0.4690,0.5042) (0.3856,0.5194) (0.3097,0.5186) (0.2382,0.5132) (0.1781,0.4931)};
\addlegendentry{Ours, $\beta=0.5$, $\lambda=0$--$6$}
\addplot[tblue2, line width=1pt, dashed, mark=none] coordinates {(0.8796,0.1279) (0.7514,0.2777) (0.6655,0.3539) (0.5876,0.4110) (0.5061,0.4596) (0.4603,0.4962) (0.4083,0.5187) (0.3696,0.5205) (0.3212,0.5125) (0.2709,0.4986)};
\addlegendentry{Ours + class name}
\addplot[tblue2, line width=1pt, densely dotted, mark=none] coordinates {(0.8682,0.1291) (0.8024,0.2250) (0.7594,0.2732) (0.7075,0.3355) (0.6534,0.3919) (0.6027,0.4375) (0.5579,0.4613) (0.5289,0.4794) (0.4948,0.4885) (0.4483,0.4853)};
\addlegendentry{Ours + caption}
\addplot[only marks, mark=o, mark size=4.2pt, tblue, line width=1.2pt] coordinates {(0.6220,0.4340)};
\addlegendentry{Ours, $\lambda=3$ (main setting)}
\addlegendimage{only marks, mark=*, mark size=2.6pt, tgray}
\addlegendentry{i2L and FLUX.2 editing with reference tokens}
\addlegendimage{only marks, mark=square*, mark size=2.6pt, tred}
\addlegendentry{Specialized stylization and general editing}
\addlegendimage{only marks, mark=diamond*, mark size=2.6pt, tteal}
\addlegendentry{Inversion and sampling-time methods}
\addlegendimage{only marks, mark=triangle*, mark size=2.2pt, tviolet, mark options={draw=white}}
\addlegendentry{Per-reference LoRA fitting and fusion}
\addplot[only marks, mark=*, mark size=2.6pt, tgray, forget plot] coordinates {(0.577,0.391)};
\node[anchor=east, font=\scriptsize, text=tgray, xshift=-7.0pt, yshift=-5.6pt] at (axis cs:0.577,0.391) {i2L + ref.};
\addplot[only marks, mark=*, mark size=2.6pt, tgray, forget plot] coordinates {(0.681,0.347)};
\node[anchor=east, font=\scriptsize, text=tgray, xshift=-7.0pt, yshift=0.0pt] at (axis cs:0.681,0.347) {i2L + ref., instr.};
\addplot[only marks, mark=*, mark size=2.6pt, tgray, forget plot] coordinates {(0.591,0.44)};
\node[anchor=east, font=\scriptsize, text=tgray, xshift=-7.0pt, yshift=4.2pt] at (axis cs:0.591,0.44) {FLUX.2 editing};
\addplot[only marks, mark=square*, mark size=2.6pt, tred, forget plot] coordinates {(0.585,0.475)};
\node[anchor=west, font=\scriptsize, text=tred, xshift=4.2pt, yshift=8.4pt] at (axis cs:0.585,0.475) {OmniStyle};
\addplot[only marks, mark=square*, mark size=2.6pt, tred, forget plot] coordinates {(0.594,0.403)};
\node[anchor=east, font=\scriptsize, text=tred, xshift=-7.0pt, yshift=4.2pt] at (axis cs:0.594,0.403) {StyleExpert};
\addplot[only marks, mark=square*, mark size=2.6pt, tred, forget plot] coordinates {(0.571,0.466)};
\node[anchor=east, font=\scriptsize, text=tred, xshift=-7.0pt, yshift=2.8pt] at (axis cs:0.571,0.466) {CSGO};
\addplot[only marks, mark=square*, mark size=2.6pt, tred, forget plot] coordinates {(0.668,0.451)};
\node[anchor=west, font=\scriptsize, text=tred, xshift=5.6pt, yshift=2.8pt] at (axis cs:0.668,0.451) {USO};
\addplot[only marks, mark=square*, mark size=2.6pt, tred, forget plot] coordinates {(0.482,0.293)};
\node[anchor=west, font=\scriptsize, text=tred, xshift=5.6pt, yshift=-2.8pt] at (axis cs:0.482,0.293) {Qwen-Image-Edit};
\addplot[only marks, mark=diamond*, mark size=2.6pt, tteal, forget plot] coordinates {(0.644,0.446)};
\node[anchor=west, font=\scriptsize, text=tteal, xshift=5.6pt, yshift=-8.4pt] at (axis cs:0.644,0.446) {StyleGallery};
\addplot[only marks, mark=diamond*, mark size=2.6pt, tteal, forget plot] coordinates {(0.658,0.53)};
\node[anchor=west, font=\scriptsize, text=tteal, xshift=5.6pt, yshift=0.0pt] at (axis cs:0.658,0.53) {StyleID};
\addplot[only marks, mark=diamond*, mark size=2.6pt, tteal, forget plot] coordinates {(0.47,0.6)};
\node[anchor=west, font=\scriptsize, text=tteal, xshift=5.6pt, yshift=1.4pt] at (axis cs:0.47,0.6) {AttentionDistillation};
\addplot[only marks, mark=diamond*, mark size=2.6pt, tteal, forget plot] coordinates {(0.571,0.561)};
\node[anchor=east, font=\scriptsize, text=tteal, xshift=-5.6pt, yshift=4.2pt] at (axis cs:0.571,0.561) {StyleSSP};
\addplot[only marks, mark=triangle*, mark size=2.2pt, tviolet, mark options={draw=white}, forget plot] coordinates {(0.42,0.525)};
\node[anchor=west, font=\scriptsize, text=tviolet, xshift=1.4pt, yshift=9.8pt] at (axis cs:0.42,0.525) {B-LoRA};
\addplot[only marks, mark=triangle*, mark size=2.2pt, tviolet, mark options={draw=white}, forget plot] coordinates {(0.531,0.336)};
\node[anchor=west, font=\scriptsize, text=tviolet, xshift=5.6pt, yshift=-4.2pt] at (axis cs:0.531,0.336) {K-LoRA};
\addplot[only marks, mark=triangle*, mark size=2.2pt, tviolet, mark options={draw=white}, forget plot] coordinates {(0.367,0.522)};
\node[anchor=east, font=\scriptsize, text=tviolet, xshift=-4.2pt, yshift=8.4pt] at (axis cs:0.367,0.522) {ZipLoRA};
\addplot[only marks, mark=triangle*, mark size=2.2pt, tviolet, mark options={draw=white}, forget plot] coordinates {(0.404,0.519)};
\node[anchor=east, font=\scriptsize, text=tviolet, xshift=-2.8pt, yshift=-21.0pt] at (axis cs:0.404,0.519) {CRAFT-LoRA};
\addplot[only marks, mark=triangle*, mark size=2.2pt, tviolet, mark options={draw=white}, forget plot] coordinates {(0.772,0.232)};
\node[anchor=east, font=\scriptsize, text=tviolet, xshift=-7.0pt, yshift=0.0pt] at (axis cs:0.772,0.232) {SplitFlux};
\node[anchor=west, font=\scriptsize, text=tblue, xshift=5.6pt, yshift=0.0pt] at (axis cs:0.8880,0.1280) {$\lambda=0$};
\node[anchor=west, font=\scriptsize, text=tblue, xshift=5.6pt, yshift=-2.8pt] at (axis cs:0.7692,0.3001) {$\lambda=2$};
\node[anchor=west, font=\scriptsize, text=tblue, xshift=4.2pt, yshift=5.6pt] at (axis cs:0.4690,0.5042) {$\lambda=4$};
\node[anchor=center, font=\scriptsize, text=tblue, xshift=0.0pt, yshift=-10.5pt] at (axis cs:0.3097,0.5186) {$\lambda=5$};
\node[anchor=east, font=\scriptsize, text=tblue, xshift=-5.6pt, yshift=0.0pt] at (axis cs:0.1781,0.4931) {$\lambda=6$};
\end{axis}
\end{tikzpicture}

%% file: main.bbl
\begin{thebibliography}{53}
\providecommand{\natexlab}[1]{#1}
\providecommand{\url}[1]{\texttt{#1}}
\expandafter\ifx\csname urlstyle\endcsname\relax
  \providecommand{\doi}[1]{doi: #1}\else
  \providecommand{\doi}{doi: \begingroup \urlstyle{rm}\Url}\fi

\bibitem[{Anthropic}(2026)]{claude}
{Anthropic}.
\newblock {Claude Opus 5.5}.
\newblock \url{https://www.anthropic.com/claude-opus-5-5}, 2026.
\newblock Large language model. Accessed November 2026.

\bibitem[Bai et~al.(2025)Bai, Cai, Chen, Chen, Chen, Cheng, Deng, Ding, Gao,
  Ge, Ge, Guo, Huang, Huang, Huang, Hui, Jiang, Li, Li, Li, Li, Lin, Lin, Liu,
  Liu, Liu, Liu, Liu, Liu, Lu, Luo, Lv, Men, Meng, Ren, Ren, Song, Sun, Tang,
  Tu, Wan, Wang, Wang, Wang, Wang, Xie, Xu, Xu, Xu, Yang, Yang, Yang, Yang, Yu,
  Zhang, Zhang, Zhang, Zheng, Zhong, Zhou, Zhou, Zhou, Zhu, and Zhu]{qwen3vl}
Shuai Bai, Yuxuan Cai, Ruizhe Chen, Keqin Chen, Xionghui Chen, Zesen Cheng,
  Lianghao Deng, Wei Ding, Chang Gao, Chunjiang Ge, Wenbin Ge, Zhifang Guo,
  Qidong Huang, Jie Huang, Fei Huang, Binyuan Hui, Shutong Jiang, Zhaohai Li,
  Mingsheng Li, Mei Li, Kaixin Li, Zicheng Lin, Junyang Lin, Xuejing Liu,
  Jiawei Liu, Chenglong Liu, Yang Liu, Dayiheng Liu, Shixuan Liu, Dunjie Lu,
  Ruilin Luo, Chenxu Lv, Rui Men, Lingchen Meng, Xuancheng Ren, Xingzhang Ren,
  Sibo Song, Yuchong Sun, Jun Tang, Jianhong Tu, Jianqiang Wan, Peng Wang,
  Pengfei Wang, Qiuyue Wang, Yuxuan Wang, Tianbao Xie, Yiheng Xu, Haiyang Xu,
  Jin Xu, Zhibo Yang, Mingkun Yang, Jianxin Yang, An Yang, Bowen Yu, Fei Zhang,
  Hang Zhang, Xi Zhang, Bo Zheng, Humen Zhong, Jingren Zhou, Fan Zhou, Jing
  Zhou, Yuanzhi Zhu, and Ke Zhu.
\newblock {Qwen3-VL} technical report.
\newblock \emph{arXiv preprint arXiv:2511.21631}, 2025.

\bibitem[{Black Forest Labs}(2025)]{flux2klein2026}
{Black Forest Labs}.
\newblock {FLUX.2}: Frontier visual intelligence.
\newblock \url{https://bfl.ai/blog/flux-2}, 2025.

\bibitem[Chung et~al.(2024)Chung, Hyun, and Heo]{chung2024styleid}
Jiwoo Chung, Sangeek Hyun, and Jae-Pil Heo.
\newblock Style injection in diffusion: A training-free approach for adapting
  large-scale diffusion models for style transfer.
\newblock In \emph{CVPR}, 2024.

\bibitem[Duan and Chen(2026)]{duan2026i2l}
Zhongjie Duan and Yingda Chen.
\newblock Compressing image style training into a single model forward.
\newblock \emph{arXiv preprint arXiv:2606.13809}, 2026.

\bibitem[Frenkel et~al.(2024)Frenkel, Vinker, Shamir, and
  Cohen-Or]{frenkel2024blora}
Yarden Frenkel, Yael Vinker, Ariel Shamir, and Daniel Cohen-Or.
\newblock Implicit style-content separation using {B-LoRA}.
\newblock In \emph{ECCV}, pages 181--198, 2024.

\bibitem[Fu et~al.(2023)Fu, Tamir, Sundaram, Chai, Zhang, Dekel, and
  Isola]{fu2023dreamsim}
Stephanie Fu, Netanel Tamir, Shobhita Sundaram, Lucy Chai, Richard Zhang, Tali
  Dekel, and Phillip Isola.
\newblock {DreamSim}: Learning new dimensions of human visual similarity using
  synthetic data.
\newblock In \emph{NeurIPS}, 2023.

\bibitem[Gal et~al.(2022)Gal, Patashnik, Maron, Bermano, Chechik, and
  Cohen-Or]{gal2022stylegannada}
Rinon Gal, Or Patashnik, Haggai Maron, Amit~H. Bermano, Gal Chechik, and Daniel
  Cohen-Or.
\newblock {StyleGAN-NADA}: {CLIP}-guided domain adaptation of image generators.
\newblock \emph{ACM TOG}, 41\penalty0 (4), 2022.

\bibitem[Gandikota et~al.(2024)Gandikota, Materzy{\'n}ska, Zhou, Torralba, and
  Bau]{gandikota2024sliders}
Rohit Gandikota, Joanna Materzy{\'n}ska, Tingrui Zhou, Antonio Torralba, and
  David Bau.
\newblock Concept sliders: {LoRA} adaptors for precise control in diffusion
  models.
\newblock In \emph{ECCV}, 2024.

\bibitem[Gao et~al.(2026)Gao, Liu, Li, Sun, Tu, Shen, Zhang, Zhao, and
  Zhang]{gao2026megastyle}
Junyao Gao, Sibo Liu, Jiaxing Li, Yanan Sun, Yuanpeng Tu, Fei Shen, Weidong
  Zhang, Cairong Zhao, and Jun Zhang.
\newblock {MegaStyle}: Constructing diverse and scalable style dataset via
  consistent text-to-image style mapping.
\newblock In \emph{NeurIPS}, 2026.

\bibitem[Gatys et~al.(2016)Gatys, Ecker, and Bethge]{gatys2016style}
Leon~A. Gatys, Alexander~S. Ecker, and Matthias Bethge.
\newblock Image style transfer using convolutional neural networks.
\newblock In \emph{CVPR}, 2016.

\bibitem[{Google Research}(2026)]{deepreview}
{Google Research}.
\newblock Analyzing technical documents with {Deep Review}.
\newblock
  \url{https://research.google/blog/analyzing-technical-documents-with-deep-review/},
  2026.
\newblock Accessed November 2026.

\bibitem[Gu et~al.(2023)Gu, Wang, Wu, Shi, Chen, Fan, Xiao, Zhao, Chang, Wu,
  Ge, Shan, and Shou]{gu2023mixofshow}
Yuchao Gu, Xintao Wang, Jay~Zhangjie Wu, Yujun Shi, Yunpeng Chen, Zihan Fan,
  Wuyou Xiao, Rui Zhao, Shuning Chang, Weijia Wu, Yixiao Ge, Ying Shan, and
  Mike~Zheng Shou.
\newblock {Mix-of-Show}: Decentralized low-rank adaptation for multi-concept
  customization of diffusion models.
\newblock In \emph{NeurIPS}, 2023.

\bibitem[Ha et~al.(2017)Ha, Dai, and Le]{ha2017hypernetworks}
David Ha, Andrew Dai, and Quoc~V. Le.
\newblock {HyperNetworks}.
\newblock In \emph{ICLR}, 2017.

\bibitem[He et~al.(2026)He, Ye, Liu, Wu, Liu, and Cai]{stylegallery2026}
Boyu He, Yunfan Ye, Chang Liu, Weishang Wu, Fang Liu, and Zhiping Cai.
\newblock {StyleGallery}: Training-free and semantic-aware personalized style
  transfer from arbitrary image references.
\newblock In \emph{CVPR}, 2026.

\bibitem[Hertz et~al.(2024)Hertz, Voynov, Fruchter, and
  Cohen-Or]{hertz2024stylealigned}
Amir Hertz, Andrey Voynov, Shlomi Fruchter, and Daniel Cohen-Or.
\newblock Style aligned image generation via shared attention.
\newblock In \emph{CVPR}, 2024.

\bibitem[Heusel et~al.(2017)Heusel, Ramsauer, Unterthiner, Nessler, and
  Hochreiter]{heusel2017fid}
Martin Heusel, Hubert Ramsauer, Thomas Unterthiner, Bernhard Nessler, and Sepp
  Hochreiter.
\newblock {GANs} trained by a two time-scale update rule converge to a local
  {N}ash equilibrium.
\newblock In \emph{NeurIPS}, 2017.

\bibitem[Ho and Salimans(2022)]{ho2022cfg}
Jonathan Ho and Tim Salimans.
\newblock Classifier-free diffusion guidance.
\newblock \emph{arXiv preprint arXiv:2207.12598}, 2022.

\bibitem[Hu et~al.(2022)Hu, Shen, Wallis, Allen-Zhu, Li, Wang, Wang, and
  Chen]{hu2022lora}
Edward~J. Hu, Yelong Shen, Phillip Wallis, Zeyuan Allen-Zhu, Yuanzhi Li, Shean
  Wang, Lu Wang, and Weizhu Chen.
\newblock {LoRA}: Low-rank adaptation of large language models.
\newblock In \emph{ICLR}, 2022.

\bibitem[Huang and Belongie(2017)]{huang2017adain}
Xun Huang and Serge Belongie.
\newblock Arbitrary style transfer in real-time with adaptive instance
  normalization.
\newblock In \emph{ICCV}, 2017.

\bibitem[Ilharco et~al.(2023)Ilharco, Ribeiro, Wortsman, Gururangan, Schmidt,
  Hajishirzi, and Farhadi]{ilharco2023task}
Gabriel Ilharco, Marco~Tulio Ribeiro, Mitchell Wortsman, Suchin Gururangan,
  Ludwig Schmidt, Hannaneh Hajishirzi, and Ali Farhadi.
\newblock Editing models with task arithmetic.
\newblock In \emph{ICLR}, 2023.

\bibitem[Johnson et~al.(2016)Johnson, Alahi, and
  Fei-Fei]{johnson2016perceptual}
Justin Johnson, Alexandre Alahi, and Li Fei-Fei.
\newblock Perceptual losses for real-time style transfer and super-resolution.
\newblock In \emph{ECCV}, 2016.

\bibitem[Li et~al.(2025{\natexlab{a}})Li, Wang, and Liu]{review}
Hong-an Li, Lanye Wang, and Jun Liu.
\newblock A review of deep learning-based image style transfer research.
\newblock \emph{The Imaging Science Journal}, 73\penalty0 (4):\penalty0
  504--526, 2025{\natexlab{a}}.

\bibitem[Li et~al.(2025{\natexlab{b}})Li, Chen, Feng, Li, Dai, Zhao, and
  He]{li2025hyperlora}
Mengtian Li, Jinshu Chen, Wanquan Feng, Bingchuan Li, Fei Dai, Songtao Zhao,
  and Qian He.
\newblock {HyperLoRA}: Parameter-efficient adaptive generation for portrait
  synthesis.
\newblock In \emph{CVPR}, pages 13114--13123, 2025{\natexlab{b}}.

\bibitem[Li et~al.(2026)Li, Cai, and Zhang]{li2026craftlora}
Yu Li, Yujun Cai, and Chi Zhang.
\newblock {CRAFT-LoRA}: Content-style personalization via rank-constrained
  adaptation and training-free fusion.
\newblock In \emph{CVPR}, 2026.
\newblock arXiv:2602.18936.

\bibitem[Lipman et~al.(2023)Lipman, Chen, Ben-Hamu, Nickel, and
  Le]{lipman2023flowmatching}
Yaron Lipman, Ricky T.~Q. Chen, Heli Ben-Hamu, Maximilian Nickel, and Matt Le.
\newblock Flow matching for generative modeling.
\newblock In \emph{ICLR}, 2023.

\bibitem[Liu et~al.(2025)Liu, Shah, Cui, and Lazebnik]{liu2025unziplora}
Chang Liu, Viraj Shah, Aiyu Cui, and Svetlana Lazebnik.
\newblock {UnZipLoRA}: Separating content and style from a single image.
\newblock In \emph{ICCV}, pages 16776--16785, 2025.

\bibitem[Liu et~al.(2023)Liu, Gong, and Liu]{liu2023rectifiedflow}
Xingchao Liu, Chengyue Gong, and Qiang Liu.
\newblock Flow straight and fast: Learning to generate and transfer data with
  rectified flow.
\newblock In \emph{ICLR}, 2023.

\bibitem[Oquab et~al.(2024)Oquab, Darcet, Moutakanni, Vo, Szafraniec, Khalidov,
  Fernandez, Haziza, Massa, El-Nouby, Assran, Ballas, Galuba, Howes, Huang, Li,
  Misra, Rabbat, Sharma, Synnaeve, Xu, Jegou, Mairal, Labatut, Joulin, and
  Bojanowski]{oquab2024}
Maxime Oquab, Timoth{\'e}e Darcet, Th{\'e}o Moutakanni, Huy Vo, Marc
  Szafraniec, Vasil Khalidov, Pierre Fernandez, Daniel Haziza, Francisco Massa,
  Alaaeldin El-Nouby, Mahmoud Assran, Nicolas Ballas, Wojciech Galuba, Russell
  Howes, Po-Yao Huang, Shang-Wen Li, Ishan Misra, Michael Rabbat, Vasu Sharma,
  Gabriel Synnaeve, Hu Xu, Herv{\'e} Jegou, Julien Mairal, Patrick Labatut,
  Armand Joulin, and Piotr Bojanowski.
\newblock {DINOv2}: Learning robust visual features without supervision.
\newblock \emph{TMLR}, 2024.

\bibitem[Ouyang et~al.(2025)Ouyang, Li, and Hou]{ouyang2025klora}
Ziheng Ouyang, Zhen Li, and Qibin Hou.
\newblock {K-LoRA}: Unlocking training-free fusion of any subject and style
  {LoRAs}.
\newblock In \emph{CVPR}, pages 13041--13050, 2025.

\bibitem[Po et~al.(2024)Po, Yang, Aberman, and Wetzstein]{po2024orthogonal}
Ryan Po, Guandao Yang, Kfir Aberman, and Gordon Wetzstein.
\newblock Orthogonal adaptation for modular customization of diffusion models.
\newblock In \emph{CVPR}, 2024.

\bibitem[Radford et~al.(2021)Radford, Kim, Hallacy, Ramesh, Goh, Agarwal,
  Sastry, Askell, Mishkin, Clark, Krueger, and Sutskever]{radford2021clip}
Alec Radford, Jong~Wook Kim, Chris Hallacy, Aditya Ramesh, Gabriel Goh,
  Sandhini Agarwal, Girish Sastry, Amanda Askell, Pamela Mishkin, Jack Clark,
  Gretchen Krueger, and Ilya Sutskever.
\newblock Learning transferable visual models from natural language
  supervision.
\newblock In \emph{ICML}, 2021.

\bibitem[Ruiz et~al.(2023)Ruiz, Li, Jampani, Pritch, Rubinstein, and
  Aberman]{ruiz2023dreambooth}
Nataniel Ruiz, Yuanzhen Li, Varun Jampani, Yael Pritch, Michael Rubinstein, and
  Kfir Aberman.
\newblock {DreamBooth}: Fine tuning text-to-image diffusion models for
  subject-driven generation.
\newblock In \emph{CVPR}, 2023.

\bibitem[Ruiz et~al.(2024)Ruiz, Li, Jampani, Wei, Hou, Pritch, Wadhwa,
  Rubinstein, and Aberman]{ruiz2024hyperdreambooth}
Nataniel Ruiz, Yuanzhen Li, Varun Jampani, Wei Wei, Tingbo Hou, Yael Pritch,
  Neal Wadhwa, Michael Rubinstein, and Kfir Aberman.
\newblock {HyperDreamBooth}: Hypernetworks for fast personalization of
  text-to-image models.
\newblock In \emph{CVPR}, 2024.

\bibitem[Schuhmann et~al.(2022)Schuhmann, Beaumont, Vencu, Gordon, Wightman,
  Cherti, Coombes, Katta, Mullis, Wortsman, Schramowski, Kundurthy, Crowson,
  Schmidt, Kaczmarczyk, and Jitsev]{schuhmann2022laion5b}
Christoph Schuhmann, Romain Beaumont, Richard Vencu, Cade Gordon, Ross
  Wightman, Mehdi Cherti, Theo Coombes, Aarush Katta, Clayton Mullis, Mitchell
  Wortsman, Patrick Schramowski, Srivatsa Kundurthy, Katherine Crowson, Ludwig
  Schmidt, Robert Kaczmarczyk, and Jenia Jitsev.
\newblock {LAION-5B}: An open large-scale dataset for training next generation
  image-text models.
\newblock In \emph{NeurIPS Datasets and Benchmarks}, 2022.

\bibitem[Shah et~al.(2024)Shah, Ruiz, Cole, Lu, Lazebnik, Li, and
  Jampani]{shah2024ziplora}
Viraj Shah, Nataniel Ruiz, Forrester Cole, Erika Lu, Svetlana Lazebnik,
  Yuanzhen Li, and Varun Jampani.
\newblock {ZipLoRA}: Any subject in any style by effectively merging {LoRAs}.
\newblock In \emph{ECCV}, pages 422--438, 2024.

\bibitem[Shenaj et~al.(2025)Shenaj, Bohdal, Ozay, Zanuttigh, and
  Michieli]{shenaj2025lorarar}
Donald Shenaj, Ondrej Bohdal, Mete Ozay, Pietro Zanuttigh, and Umberto
  Michieli.
\newblock {LoRA.rar}: Learning to merge {LoRAs} via hypernetworks for
  subject-style conditioned image generation.
\newblock In \emph{ICCV}, 2025.

\bibitem[Somepalli et~al.(2024)Somepalli, Gupta, Gupta, Palta, Goldblum,
  Geiping, Shrivastava, and Goldstein]{somepalli2024}
Gowthami Somepalli, Anubhav Gupta, Kamal Gupta, Shramay Palta, Micah Goldblum,
  Jonas Geiping, Abhinav Shrivastava, and Tom Goldstein.
\newblock Investigating style similarity in diffusion models.
\newblock In \emph{ECCV}, 2024.

\bibitem[Soria et~al.(2023)Soria, Li, Rouhani, and Sappa]{soria2023}
Xavier Soria, Yachuan Li, Mohammad Rouhani, and Angel~D. Sappa.
\newblock Tiny and efficient model for the edge detection generalization.
\newblock In \emph{ICCV Workshops}, 2023.

\bibitem[Tan et~al.(2025)Tan, Liu, Yang, Xue, and Wang]{tan2024ominicontrol}
Zhenxiong Tan, Songhua Liu, Xingyi Yang, Qiaochu Xue, and Xinchao Wang.
\newblock {OminiControl}: Minimal and universal control for diffusion
  transformer.
\newblock In \emph{ICCV}, 2025.

\bibitem[Tschannen et~al.(2025)Tschannen, Gritsenko, Wang, Naeem,
  Alabdulmohsin, Parthasarathy, Evans, Beyer, Xia, Mustafa, H{\'e}naff,
  Harmsen, Steiner, and Zhai]{tschannen2025siglip2}
Michael Tschannen, Alexey Gritsenko, Xiao Wang, Muhammad~Ferjad Naeem, Ibrahim
  Alabdulmohsin, Nikhil Parthasarathy, Talfan Evans, Lucas Beyer, Ye Xia, Basil
  Mustafa, Olivier H{\'e}naff, Jeremiah Harmsen, Andreas Steiner, and Xiaohua
  Zhai.
\newblock {SigLIP 2}: Multilingual vision-language encoders with improved
  semantic understanding, localization, and dense features.
\newblock \emph{arXiv preprint arXiv:2502.14786}, 2025.

\bibitem[Wang et~al.(2024)Wang, Spinelli, Wang, Bai, Qin, and
  Chen]{wang2024instantstyle}
Haofan Wang, Matteo Spinelli, Qixun Wang, Xu Bai, Zekui Qin, and Anthony Chen.
\newblock {InstantStyle}: Free lunch towards style-preserving in text-to-image
  generation.
\newblock \emph{arXiv preprint arXiv:2404.02733}, 2024.

\bibitem[Wang et~al.(2025)Wang, Liu, Lin, Liu, Yi, Wang, and
  Ma]{wang2025omnistyle}
Ye Wang, Ruiqi Liu, Jiang Lin, Fei Liu, Zili Yi, Yilin Wang, and Rui Ma.
\newblock {OmniStyle}: Filtering high quality style transfer data at scale.
\newblock In \emph{CVPR}, 2025.

\bibitem[Wu et~al.(2025)Wu, Li, Zhou, Lin, Gao, Yan, ming Yin, Bai, Xu, Chen,
  Chen, Tang, Zhang, Wang, Yang, Yu, Cheng, Liu, Li, Zhang, Meng, Wei, Ni,
  Chen, Cao, Peng, Qu, Wu, Wang, Yu, Wen, Feng, Xu, Wang, Zhang, Zhu, Wu, Cai,
  and Liu]{wu2025qwenimage}
Chenfei Wu, Jiahao Li, Jingren Zhou, Junyang Lin, Kaiyuan Gao, Kun Yan, Sheng
  ming Yin, Shuai Bai, Xiao Xu, Yilei Chen, Yuxiang Chen, Zecheng Tang, Zekai
  Zhang, Zhengyi Wang, An Yang, Bowen Yu, Chen Cheng, Dayiheng Liu, Deqing Li,
  Hang Zhang, Hao Meng, Hu Wei, Jingyuan Ni, Kai Chen, Kuan Cao, Liang Peng,
  Lin Qu, Minggang Wu, Peng Wang, Shuting Yu, Tingkun Wen, Wensen Feng,
  Xiaoxiao Xu, Yi Wang, Yichang Zhang, Yongqiang Zhu, Yujia Wu, Yuxuan Cai, and
  Zenan Liu.
\newblock {Qwen-Image} technical report.
\newblock \emph{arXiv preprint arXiv:2508.02324}, 2025.

\bibitem[Wu et~al.(2026)Wu, Huang, Cheng, Wu, Tian, Luo, Ding, and
  He]{wu2025uso}
Shaojin Wu, Mengqi Huang, Yufeng Cheng, Wenxu Wu, Jiahe Tian, Yiming Luo, Fei
  Ding, and Qian He.
\newblock Unified customized generation by disentangled reward modeling.
\newblock In \emph{CVPR}, pages 34418--34427, 2026.

\bibitem[Xing et~al.(2025)Xing, Wang, Sun, Wang, Bai, Ai, Huang, and
  Li]{xing2024csgo}
Peng Xing, Haofan Wang, Yanpeng Sun, Qixun Wang, Xu Bai, Hao Ai, Renyuan Huang,
  and Zechao Li.
\newblock {CSGO}: Content-style composition in text-to-image generation.
\newblock In \emph{NeurIPS}, 2025.

\bibitem[Xu et~al.(2025)Xu, Xi, Wang, Mao, and Cheng]{xu2025stylessp}
Ruojun Xu, Weijie Xi, Xiaodi Wang, Yongbo Mao, and Zach Cheng.
\newblock {StyleSSP}: Sampling startpoint enhancement for training-free
  diffusion-based method for style transfer.
\newblock In \emph{CVPR}, pages 18260--18269, 2025.

\bibitem[Yang et~al.(2024)Yang, Kang, Huang, Zhao, Xu, Feng, and
  Zhao]{yang2024depthv2}
Lihe Yang, Bingyi Kang, Zilong Huang, Zhen Zhao, Xiaogang Xu, Jiashi Feng, and
  Hengshuang Zhao.
\newblock Depth anything {V2}.
\newblock In \emph{NeurIPS}, 2024.

\bibitem[Yang et~al.(2026)Yang, Wang, Wang, Zhang, Chen, and
  He]{yang2026splitflux}
Yitong Yang, Yinglin Wang, Changshuo Wang, Yongjun Zhang, Ziyang Chen, and
  Shuting He.
\newblock {SplitFlux}: Learning to decouple content and style from a single
  image.
\newblock In \emph{CVPR}, pages 572--582, 2026.

\bibitem[Ye et~al.(2023)Ye, Zhang, Liu, Han, and Yang]{ye2023ipadapter}
Hu Ye, Jun Zhang, Sibo Liu, Xiao Han, and Wei Yang.
\newblock {IP-Adapter}: Text compatible image prompt adapter for text-to-image
  diffusion models.
\newblock \emph{arXiv preprint arXiv:2308.06721}, 2023.

\bibitem[Zhang et~al.(2018)Zhang, Isola, Efros, Shechtman, and
  Wang]{zhang2018lpips}
Richard Zhang, Phillip Isola, Alexei~A. Efros, Eli Shechtman, and Oliver Wang.
\newblock The unreasonable effectiveness of deep features as a perceptual
  metric.
\newblock In \emph{CVPR}, 2018.

\bibitem[Zhou et~al.(2025)Zhou, Gao, Chen, and
  Huang]{zhou2025attentiondistillation}
Yang Zhou, Xu Gao, Zichong Chen, and Hui Huang.
\newblock Attention distillation: A unified approach to visual characteristics
  transfer.
\newblock In \emph{CVPR}, 2025.

\bibitem[Zhu et~al.(2026)Zhu, Ouyang, Kang, Wang, Zhou, Li, Cheng, and
  Hou]{styleexpert2026}
Shihao Zhu, Ziheng Ouyang, Yijia Kang, Qilong Wang, Mi Zhou, Bo Li, Ming-Ming
  Cheng, and Qibin Hou.
\newblock Mixture of style experts for diverse image stylization.
\newblock In \emph{CVPR}, pages 30500--30510, 2026.

\end{thebibliography}
